\documentclass{article}

\usepackage[main, final]{neurips_2026}
\usepackage[utf8]{inputenc}
\usepackage[T1]{fontenc}
\usepackage{hyperref}
\usepackage{url}
\usepackage{booktabs}
\usepackage{amsfonts}
\usepackage{microtype}
\usepackage{xcolor}
\usepackage{textcomp}

\makeatletter
\newcommand\blfootnote[1]{%
  \begingroup
  \renewcommand\thefootnote{}%
  \long\def\@makefntext##1{\noindent##1}%
  \begin{NoHyper}\footnotetext{#1}\end{NoHyper}%
  \endgroup
}
\makeatother

\providecommand{\yen}{\textyen}

\usepackage{graphicx}
\usepackage{subcaption}
\usepackage{multirow}
\usepackage{amsmath}
\usepackage{amssymb}
\usepackage{amsthm}
\usepackage{mathtools}
\usepackage{algorithm}
\usepackage{algorithmic}
\usepackage{placeins}
\usepackage{tcolorbox}
\usepackage{enumitem}
\usepackage{listings}
\usepackage[capitalize,noabbrev]{cleveref}
\usepackage{wrapfig}

\lstdefinestyle{json}{
    basicstyle=\small\ttfamily,
    columns=fullflexible,
    breaklines=true,
    frame=single,
    backgroundcolor=\color{gray!5},
    rulecolor=\color{gray!50},
}

\theoremstyle{plain}

\theoremstyle{definition}

\theoremstyle{remark}

\usepackage{float}                            %
\tcbuselibrary{breakable}                     %

\newcommand{\rev}[1]{{\color{black}#1}}
\newenvironment{revenv}{\color{black}}{}

\newcommand{\revcolor}{\color{black}}

\title{Learning to Surpass: Training Tool-Using Agents with Anchored Feedback}

\author{John Gkountouras$^{1,2}$ \quad
Fengjun Wang$^{2}$ \quad
Angelantonio Castelli$^{2}$ \quad
Satendra Kumar$^{2}$\\
$^{1}$ILLC, University of Amsterdam\\
$^{2}$Booking.com
}

\begin{document}

\maketitle

\blfootnote{Work done during an internship at Booking.com. Corresponding author: \href{mailto:i.gkountouras@uva.nl}{i.gkountouras@uva.nl}}
\begin{abstract}
Training tool-using agents for planning is challenging when high-quality demonstrations exist only as final outcomes without the intermediate tool traces that produced them. A common response is to impute traces and apply imitation learning, but this approach is indirect and structurally limited to matching the reference rather than improving upon it. We propose anchored comparative feedback: rather than imitating a reference plan, we train agents to surpass it under a comparative LLM judge while satisfying hard constraints. The anchor provides a stable optimization target, and comparing two identically rendered plans neutralizes surface-level judge biases. On TripTailor, a tool-augmented travel planning benchmark, anchored GRPO achieves 80.1\% final success rate compared to 43.7\% for imitation learning on imputed traces, with gains on both constraint satisfaction and LLM-judged preference that persist across judge families, rubrics, and a held-out reward model. Gains generalize beyond TripTailor, with a fivefold improvement on the held-out TravelPlanner benchmark. These results suggest that anchored comparative feedback offers an effective approach for learning transferable tool-using planners from outcome-only supervision.
\end{abstract}

\section{Introduction}

Large language models increasingly act as \emph{tool-using agents} that interleave language generation with calls to external APIs, search systems, and structured databases \citep{yao2022react,schick2023toolformer,qin2023toolllm,li2023apibank}. This paradigm is especially compelling for planning and decision-making, where tools provide grounded state information and the model must synthesize multi-step choices into a coherent plan. Yet even when tool access is available, producing plans that are simultaneously \emph{valid} and \emph{high-quality} remains difficult. A core reason is that the planning objective is only \emph{partially specifiable}: some requirements can be verified programmatically (e.g., budget feasibility, entity validity in a database), but others are inherently holistic and comparative (e.g., whether an itinerary is well-personalized or makes sensible trade-offs). This tension is explicit in constrained generation benchmarks like TripTailor \citep{wang2025triptailor}, which combines programmatic feasibility checks with preference-based evaluation against human reference plans. Multiple plans may satisfy all constraints yet differ substantially in subjective quality. Rule compliance can be measured; ``goodness'' often cannot.

A second challenge concerns what kind of supervision is available for training tool-using planners. In many practical settings, we can obtain high-quality \emph{outcomes} (e.g., curated itineraries, final reports, resolved tickets, completed code changes), but do \emph{not} observe the intermediate tool interactions producing them.
A common response is to \emph{impute} missing intermediate steps and train via imitation: constructing tool traces or teacher trajectories and applying supervised fine-tuning \citep{schick2023toolformer,qin2023toolllm,li2023apibank, xu2026unlockingimplicitexperiencesynthesizing}.
This approach produces broad tool competence but relies on the fidelity of reconstructed trajectories and structurally limits the model to imitating the reference rather than improving upon it.
When strong outcome-level artifacts already exist, we would like to \emph{directly leverage} them as targets for training, rather than as templates to copy.

We propose \textbf{anchored comparative feedback} as a way to train tool-using planners from outcome-only supervision.
The key idea is to treat a high-quality outcome as an \emph{anchor} and train the agent to satisfy verifiable constraints while \emph{improving upon} the anchor under a comparative LLM judge.
Rather than asking a judge for an absolute score (``is this plan good?''), we ask it to compare the model's plan against the anchor (``is this plan better than the reference?'').
This anchored formulation provides a stable optimization target: \rev{the preference reward depends on how the plan compares with the anchor}, while hard constraint gates prevent trading validity for superficial judge-preferred artifacts.
Anchors can come from human references or synthetic data; this choice defines what the model is encouraged to surpass.
We instantiate this approach using Group Relative Policy Optimization \citep{shao2024deepseekmath} with gated rewards that zero out preference signal for constraint-violating trajectories.
\rev{Prior work compares against references in single-turn generation (Section~\ref{sec:related}). Here the reference has no tool calls, so the policy has to find its own, and only plans that pass the hard constraints receive the comparison reward.}

Our goal is not to claim universal benefit but to characterize when anchored feedback helps for constrained planning. We address four questions through experiments on TripTailor: how anchor-based improvement compares to trace-imputation under outcome-only supervision; how human versus synthetic anchors shape constraint satisfaction and preference; how verifiable constraints should combine with comparative preference rewards to resist judge biases; and how stable the results are across judge families, rubrics, and protocols~\citep{JudgeMTBench,gu2024llmasajudgesurvey}.
Our main contributions are:
\begin{itemize}[leftmargin=*]
    \item \textbf{Anchored feedback outperforms trajectory imitation.} When only outcome-level demonstrations exist, anchored GRPO achieves 80.1\% final success versus 43.7\% for supervised fine-tuning on imputed traces, with gains on both constraint satisfaction (\rev{+34} points) and LLM-judged preference (+22 points); see Section~\ref{subsec:benchmark} for metric definitions.
    \item \textbf{Human anchors generalize better than synthetic anchors.} Both achieve strong in-distribution performance, but human-anchored training shows superior transfer to held-out evaluation rubrics, suggesting that synthetic anchors may encode teacher-specific biases.
    \item \textbf{Hard constraint gating prevents preference gaming.} Without anchoring, optimization concentrates on verifiable constraints at the expense of holistic quality (97.9\% rationality but only 38.5\% LLM wins). Anchored gated rewards achieve balanced improvements on both axes.
    \item \textbf{Improvements are robust and transferable.} Gains persist across judge families (GPT-4o, Claude\rev{, and two open-weights judges}), evaluation paradigms (LLM judges, contrastive reward model), and rubric designs (training-aligned and orthogonal). \rev{A human evaluation on the full test set confirms the gain over the base model.} Constraint-satisfaction skills transfer to related benchmarks, with a fivefold improvement on TravelPlanner.
\end{itemize}

\begin{figure}[t]
\centering
\includegraphics[width=0.84\textwidth]{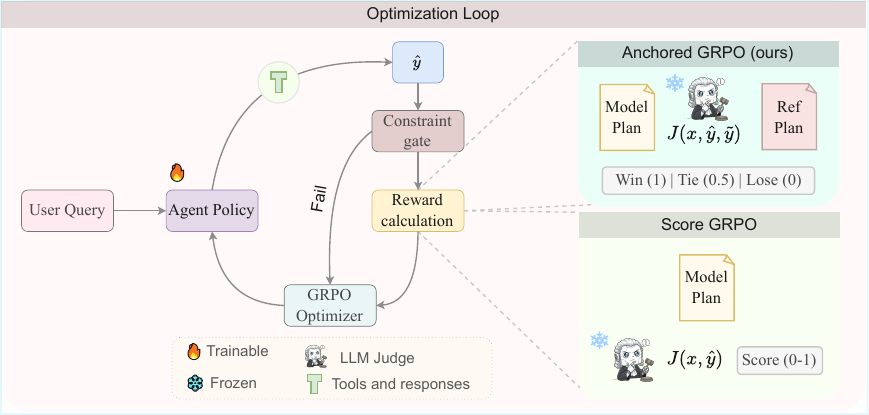}
\caption{\textbf{Anchored GRPO training overview.} (Left) The optimization loop (single rollout): the agent policy generates a plan $\hat{y}$ from a user query, which passes through a constraint gate before reward calculation. (Right) Comparison of reward formulations: \emph{Anchored GRPO} (ours) compares the model's plan against a reference plan $\tilde{y}$ via an LLM judge $J(x, \hat{y}, \tilde{y})$, yielding win/tie/lose outcomes. \emph{Score GRPO} uses absolute scoring $J(x, \hat{y})$ without a reference, which can be exploited through superficial artifacts.}
\label{fig:method_overview}
\end{figure}

\section{Related work}
\label{sec:related}

\textbf{Tool-using agents and trace-based supervision.}
A standard approach to training tool-using agents is to collect or synthesize trajectories that include tool calls and observations, then apply supervised fine-tuning. Methods differ in how traces are obtained: filtering API calls by predictive value \citep{schick2023toolformer}, annotating solution paths \citep{qin2023toolllm}, manually constructing API chains \citep{li2023apibank}, or synthesizing trajectories with teacher models \citep{xu2026unlockingimplicitexperiencesynthesizing}. This paradigm has produced broad tool competence, but it implicitly assumes access to tool traces or a reliable procedure for constructing them.
Our setting departs from this assumption: we focus on \emph{outcome-only} supervision, where high-quality final plans exist but intermediate tool interactions are unknown. Trace imputation in this setting is indirect and structurally limited to matching the reference.

\textbf{Preference-based alignment and AI feedback.}
RLHF popularized optimizing language models using preference feedback \citep{instructgpt}, and RLAIF replaces human labels with AI-generated preferences, enabling scalable alignment and quality optimization \citep{bai2022constitutional,lee2024rlaif}.
In parallel, direct preference optimization methods provide non-RL alternatives for learning from pairwise preferences \citep{rafailov2023direct}.
Our work builds on comparative feedback formulations, using a reference plan as an anchor. The judge evaluates both plans on the same rubric, and we derive a comparative outcome from their relative scores. This anchored setup is tailored to constrained planning where high-quality reference outcomes exist.
\rev{Pairwise-RL \citep{xu2025pairwiserl} and DPO with reference-guided judges \citep{shi2026references} also train against a reference, and self-play fine-tuning \citep{chen2024spin} contrasts a model's generations with human responses. These methods address single-turn generation. Our reference has no tool calls, and only plans that pass the constraint gate are compared with it.}

\textbf{LLM-as-a-judge.}
Using strong LLMs as evaluators is now common in open-ended generation, and MT-Bench helped operationalize judge-based pairwise comparisons while documenting practical biases such as position and verbosity effects \citep{JudgeMTBench}.
More recent meta-evaluations and surveys systematize how to design, prompt, and audit LLM judges \citep{gu2024llmasajudgesurvey}.
\rev{When a judge is used for training, its} vulnerabilities can induce reward hacking, including attacks that exploit superficial prompt artifacts \citep{zhao2025one}.
These findings motivate our emphasis on robustness checks (e.g., order randomization, multiple judge families, rubric variation) when using LLM judge output as optimization signals.

\textbf{Group-based policy optimization for LLMs.}
GRPO was introduced as a PPO-family optimizer using multiple samples per prompt and within-group baselines to avoid training an explicit value function \citep{shao2024deepseekmath}.
While GRPO is agnostic to the source of reward, most of the existing research focuses on verifiable or automatically checkable signals (e.g., correctness in reasoning tasks).
Our setting differs in that we combine (i) verifiable constraint checks with (ii) comparative, reference-anchored preference rewards, and study how this composition affects constraint satisfaction and plan quality in tool-augmented planning.

\textbf{Outcome-level anchors and imputing intermediate steps.}
Several lines of work exploit knowledge of desired outcomes to shape intermediate decisions, including approaches that select or refine intermediate actions based on information gain signals in multi-turn agents \citep{wang2025igpo} and methods that learn latent reasoning structure for long-form generation \citep{gurung2025learning}.
These are complementary to our approach. \rev{We do not impute or supervise intermediate tool traces. We use the anchor outcome directly as a \emph{comparison target} for preference optimization and enforce explicit verifiable constraints during training.}

\section{Methodology}
\label{sec:methodology}

\subsection{Problem setup}

We study itinerary generation as a tool-using planning problem. Each instance provides a user request $x$ (destination, dates, budget, preferences) and access to external tools that query a sandbox database of hotels, restaurants, attractions, and transportation. Let $\tau = (a_{1:T}, o_{1:T})$ denote a full interaction trajectory, where each $a_t$ is either a tool call or final plan token emission, and each $o_t$ is the corresponding tool response. A policy $\pi_\theta$ generates trajectories by interleaving tool calls with tool-conditioned continuation; each action conditions on the history of previous actions and observations. The trajectory terminates by emitting a structured JSON plan $y = y(\tau)$. The schema is provided in Appendix~\ref{app:data_processing}. There is no user interaction; the agent generates the plan in a single pass. We disable thinking tokens, so the agent emits tool calls and the final plan directly with no interleaved reasoning.

For each request, we have access to a reference plan $\tilde{y}$ (human-authored or synthetic), but we do not observe the intermediate tool traces that produced it. The policy must learn its own tool-use sequence\rev{, since the reference comes without one. The reference is also not necessarily optimal, and the goal is to surpass it.}

\subsection{Anchored comparative feedback}

The central idea is to train the policy to improve upon a reference plan under a comparative LLM judge. For each request $x$, we provide the reference $\tilde{y}$ and ask a judge $J$ to compare the candidate plan $y$ against $\tilde{y}$ under a fixed rubric:
\begin{equation}
s = J(x, y, \tilde{y}) \in \{\text{loss}, \text{tie}, \text{win}\}.
\end{equation}
The anchored design \rev{defines what the model should surpass}. This matches how preference-based evaluation is operationalized in benchmarks where multiple valid solutions exist. In practice, the judge scores both plans on a 1--5 scale; we derive win if the model's score exceeds the reference's, tie if equal, and loss otherwise (see Appendix~\ref{app:rubrics} for prompts).

\subsection{Hard-gated reward}

Plans must satisfy verifiable constraints (valid entities, budget feasibility, no repeated venues, appropriate meal prices, reasonable visit durations; see Appendix~\ref{app:constraints} for complete definitions) in addition to being preferred by the judge. Let $\mathcal{C}(\tau) \in \{0,1\}$ indicate whether all constraints pass for trajectory $\tau$. We combine constraint satisfaction with comparative preference via a gated reward:
\begin{equation}
R(\tau) = \mathcal{C}(\tau) \cdot \rev{\bigl(}r_{\text{pref}}(s) \rev{+ r_{\text{rule}}(\tau)\bigr)}, \quad \text{where } r_{\text{pref}}(s) = \begin{cases} 1 & s = \text{win} \\ 0.5 & s = \text{tie} \\ 0 & s = \text{loss} \end{cases}
\label{eq:gated_reward}
\end{equation}
\rev{Here $r_{\text{rule}}(\tau) \ge 0$ is a weighted sum of rule-based checks on the plan, such as budget and route efficiency (Appendix~\ref{app:reward_terms}). The preference term is the only part of the reward that uses the judge.}
If any constraint fails, the trajectory receives $R(\tau) = 0$ regardless of the preference of the judge LLM. This treats constraints as non-negotiable feasibility gates: the policy receives optimization pressure only within the feasible set, preventing it from trading constraint satisfaction for judge-preferred artifacts. The tie reward reflects that matching a high-quality anchor provides a useful signal, though surpassing it is preferred.

\subsection{Policy optimization}

We optimize $\pi_\theta$ with Group Relative Policy Optimization (GRPO), a critic-free method that estimates baselines from multiple samples per prompt \citep{shao2024deepseekmath}. For each request $x$, we sample $K$ trajectories from the current policy and compute their gated rewards. GRPO forms within-group advantages by centering and normalizing, then applies a clipped policy-gradient update. Because rewards are gated, infeasible samples contribute zero reward and only influence training through their effect on the group baseline; the update thus emphasizes improving over alternative feasible rollouts for the same prompt. We provide the complete algorithm specification in Appendix~\ref{app:algorithm}.

During training, each trajectory includes the full tool interaction sequence and final JSON plan. We compute the policy-gradient loss only over model-emitted tokens (tool-call strings and the final JSON plan); tool responses are included in the context as observations but are never scored under the policy loss. At inference, the trained policy produces a complete plan in one pass.

\subsection{Mitigating LLM-as-a-judge biases}
\label{subsec:judge_biases}

Using LLM judges as training signals raises concerns about reward hacking: the policy might exploit judge-specific biases \rev{without improving plan quality}. Recent work has cataloged systematic vulnerabilities in LLM evaluation \citep{ye2025justice,thakur2025judging}, including demonstrations that adversarial phrases can inflate scores without improving content \citep{raina-etal-2024-llm} and that even ``null models'' outputting constant responses can achieve high win rates \citep{zheng2025cheating}. We design our training and evaluation protocol to address the major known failure modes, making it difficult for the policy to learn superficial shortcuts. These choices address known biases; Section~\ref{subsec:evaluator_robustness} verifies robustness empirically across judge families and rubrics. We cannot rule out yet-uncharacterized vulnerabilities, but improvements transfer across all evaluation conditions tested.

\textbf{Position bias.} The tendency to favor responses appearing in certain positions is well-documented \citep{wang-etal-2024-large-language-models-fair,shi2025judgingjudgessystematicstudy,thakur2025judging}. During evaluation, we control for this by running each pairwise comparison twice with swapped presentation order and averaging outcomes. During training, we randomly swap the model output and the anchor positions for each sample, preventing the policy from learning position-dependent artifacts.

\textbf{Self-enhancement bias.} LLM evaluators tend to prefer their own outputs \citep{ye2025justice,JudgeMTBench}. We address this by using \rev{Gemini-2.5-Flash-Lite} as the training judge while evaluating with GPT-4o and Claude-4.5-Haiku, models from different providers with distinct architectures. This cross-family design provides evidence that learned improvements generalize beyond the training judge's specific preferences.

\textbf{Length and style biases.} Judges tend to prefer longer or more visually formatted responses regardless of content quality \citep{park-etal-2024-offsetbias,huang-etal-2025-empirical,chen-etal-2024-humans}. We substantially reduce this attack surface by requiring all policies to output pure JSON with a fixed schema, then rendering plans to natural language via a deterministic template before judge presentation. Compared plans thus have nearly identical length and formatting, removing surface variation that judges might exploit. We also disable chain-of-thought during tool interaction.

\section{Experiments}
\label{sec:experiments}

We evaluate anchored comparative feedback on TripTailor \citep{wang2025triptailor}, a tool-augmented travel planning benchmark where models call tools against a sandbox database to retrieve valid entities and prices, condition on tool outputs across multiple calls, and emit complete multi-day itineraries as structured plans. The sandbox design enables fully reproducible experiments without real API calls, while the multi-day planning task requires coordination across accommodations, meals, attractions, and transportation. TripTailor includes human-curated reference plans for each query, which we use as anchors for comparative feedback.

\subsection{Benchmark and evaluation metrics}
\label{subsec:benchmark}

We use the TripTailor test split containing 703 user requests spanning \rev{2 to 7-day} itineraries. Each request specifies destination, dates, budget, and preference constraints. The environment exposes a sandbox database of points of interest across multiple cities, including hotels, restaurants, attractions, and transportation options. Following TripTailor~\citep{wang2025triptailor}, we report metrics across \rev{three} dimensions. \textbf{Feasibility} checks that all referenced entities exist in the sandbox (Within Sandbox) and all mandatory fields are present (Complete Information). \textbf{Rationality} checks five verifiable constraints: total cost within budget, no repeated restaurants or attractions, meal prices within the requested tier, and activity durations within recommended ranges. For both, given $m$ sub-constraints over $n$ samples, we report micro $= \frac{1}{mn}\sum_{i,j} \mathbf{1}[c_{ij}]$ (average sub-constraint pass rate) and macro $= \frac{1}{n}\sum_i \mathbf{1}[\bigwedge_j c_{ij}]$ (fraction where all sub-constraints pass). \rev{A plan is \emph{Valid} if all feasibility and rationality sub-constraints pass.} \textbf{Personalization} combines two complementary signals against the human reference. (1) The \emph{LLM-Win} metric aggregates four comparisons (two judges, GPT-4o and Claude-4.5-Haiku, times two presentation orderings); each judge scores both plans on a 1--5 scale, and a sample counts as \rev{a win} only if the model's averaged score strictly exceeds the reference's, controlling for judge-specific and position effects~\citep{JudgeMTBench,wang-etal-2024-large-language-models-fair}. \rev{When a judge response cannot be parsed, that judgment is left out of the comparison.} (2) The \emph{Reward Model (RM)}, following \citet{wang2025triptailor}, is a Qwen2.5-1.5B\rev{-Instruct} model fine-tuned with a contrastive ranking objective on pairwise preference data (Appendix~\ref{app:rm_training}); it is never used during policy optimization and serves purely as a held-out evaluator, differing from the LLM judges in architecture and training signal (contrastive ranking on human-versus-retrieved negatives\rev{, where the judges use prompted pairwise comparison}), so a \rev{win under both is stronger evidence of quality} than either alone. \textbf{Final Surpass}, our primary metric, is $\text{Valid} \wedge (\text{LLM} \vee \text{RM})$\rev{, following TripTailor. We also report \emph{Strict} Final Surpass, $\text{Valid} \wedge \text{LLM} \wedge \text{RM}$, which requires both evaluators to prefer the plan}.

\subsection{Training data and baselines}
\label{subsec:training}

TripTailor provides 3,145 training queries with human-curated itineraries in free-form narrative text. We convert these to structured JSON using Gemini-3.0-Pro (see Appendix~\ref{app:data_preparation}). These outcome-level plans serve as anchors during GRPO training; no intermediate tool traces are available or used.

We use Qwen3-4B-Instruct\rev{-2507} as our base model and fine-tune using GRPO \citep{shao2024deepseekmath} with hard-gated rewards: plans violating any constraint receive reward 0, while valid trajectories receive \rev{the reward of Equation~\ref{eq:gated_reward}, whose preference term gives} 1 for win, 0.5 for tie\rev{,} and 0 for loss. Full training configurations appear in Appendix~\ref{app:implementation}.

We compare against \rev{five} alternatives. The \textbf{Baseline} is Qwen3-4B-Instruct\rev{-2507} without post-training. \textbf{SFT} applies supervised fine-tuning on imputed tool traces following the trajectory-construction paradigm common in tool-learning \citep{schick2023toolformer,qin2023toolllm}: we reverse-engineer tool call trajectories from the human-authored final plans by imputing the search queries and tool responses that would retrieve exactly those entities, an oracle reconstruction that is correct by design (see Appendix~\ref{app:sft_imputation}). \textbf{Score GRPO} applies GRPO with pointwise judge scores instead of anchored comparison, using the same rubric with comparison-specific language removed; this isolates the effect of anchored versus absolute scoring. \textbf{Syn-Anchored GRPO} applies GRPO with synthetic teacher anchors instead of human references, where anchors are generated using Gemini-3.0-Pro with the \textbf{workflow} method from \citet{wang2025triptailor}, selected as the best-performing approach in their evaluation; applying this method directly to test queries yields our Gemini-3.0-Pro baseline. \rev{The three GRPO variants share all rule-based reward terms and differ only in the preference term.}

\subsection{Main results}
\label{subsec:mainresults}

\begin{table}[t]
\centering
\caption{Main results on TripTailor (703 requests). Micro/Macro = average/all sub-constraints satisfied. LLM/RM = preference win rate against human references via LLM judge / reward model. \rev{Valid = all sub-constraints satisfied.} Final = Valid $\wedge$ (LLM $\vee$ RM), following TripTailor\rev{; Strict = Valid $\wedge$ LLM $\wedge$ RM}. Best results in \textbf{bold}. $\dagger$ = from \citet{wang2025triptailor}.}
\label{tab:main_results}
\setlength{\tabcolsep}{4pt}
\begin{tabular}{l cc cc cc c cc}
\toprule
& \multicolumn{2}{c}{Feasibility} & \multicolumn{2}{c}{Rationality} & \multicolumn{2}{c}{Personalization} & & \multicolumn{2}{c}{Final} \\
\cmidrule(lr){2-3} \cmidrule(lr){4-5} \cmidrule(lr){6-7} \cmidrule(lr){9-10}
Model & Micro & Macro & Micro & Macro & LLM & RM & \rev{Valid} & Surpass & \rev{Strict} \\
\midrule
Workflow$_{\text{4o-mini}}$$^\dagger$ & 98.3 & 97.3 & 91.6 & 63.7 & 15.8 & 11.8 & \rev{--} & 16.2 & \rev{--} \\
Baseline (Qwen3-4B) & 97.7 & 95.4 & 84.6 & 47.5 & 45.4 & 46.5 & \rev{46.7} & 34.1 & \rev{11.1} \\
SFT (imputed traces) & \rev{98.6} & 97.9 & 89.1 & 60.2 & 39.5 & 48.5 & \rev{60.2} & 43.7 & \rev{12.2} \\
Score GRPO & 96.0 & 92.2 & \textbf{99.5} & \textbf{97.9} & 38.5 & 66.3 & \rev{90.3} & 71.3 & \rev{24.5} \\
Syn-Anchored GRPO & \textbf{99.0} & \textbf{98.3} & 98.2 & 92.3 & 43.2 & \textbf{68.1} & \rev{91.2} & 74.4 & \rev{26.5} \\
\midrule
Gemini-3.0-Pro & 95.2 & 91.7 & 93.3 & 74.7 & 59.6 & 44.1 & \rev{72.0} & 52.6 & \rev{20.9} \\
Anchored GRPO & 97.9 & 96.6 & 98.5 & 94.5 & \textbf{61.6} & 67.7 & \rev{\textbf{91.6}} & \textbf{80.1} & \rev{\textbf{38.4}} \\
\bottomrule
\vspace{-0.5cm}
\end{tabular}
\end{table}

Table~\ref{tab:main_results} presents our main results. The baseline Qwen3-4B achieves reasonable feasibility (95.4\% macro) but struggles with rationality constraints (47.5\% macro), yielding only 34.1\% Final Surpass. Trajectory imitation via SFT improves rationality to 60.2\% and achieves 43.7\% Final Surpass, a \rev{9.6-point} gain. However, SFT's LLM win rate actually decreases relative to the baseline (39.5\% versus 45.4\%). This is expected\rev{, since} imitation learning optimizes to match the reference distribution \rev{and its} outputs tend to be similar to the anchor in quality. Under our strict-win criterion, such outputs \rev{often} register as ties.

Anchored GRPO achieves 80.1\% Final Surpass, more than doubling the baseline and substantially outperforming both SFT and the Gemini-3.0-Pro teacher (52.6\%). The improvements reflect gains on both constraint satisfaction and preference alignment: macro rationality rises from 47.5\% to 94.5\%, while LLM wins increase from 45.4\% to 61.6\%. \rev{Anchored GRPO's Final Surpass is significantly higher than that of every other method, including the closest competitor, Syn-Anchored GRPO (Appendix~\ref{app:pairwise}).} \rev{The same recipe also carries over to a second model family. On Gemma-4-E4B-it, it raises validity from 46.7\% to 84.6\% and the reward-model win rate from 60.9\% to 81.2\% (Appendix~\ref{app:backbones}).}

Score GRPO, which uses pointwise scores without anchoring, achieves the highest rationality (97.9\% macro) but the lowest LLM win rate among GRPO methods (38.5\%). This suggests that without an anchor to ground the preference signal, optimization pressure concentrates on verifiable constraints at the expense of holistic quality. Syn-Anchored GRPO, which uses synthetic Gemini-generated anchors, achieves strong Final Surpass (74.4\%) but lower LLM wins than Anchored GRPO (43.2\% versus 61.6\%). The gap indicates that anchor quality affects preference alignment:
human-curated anchors provide a stronger signal for what constitutes
a well-personalized plan (\rev{18.3 points more LLM wins};
Appendix~\ref{app:pairwise}).

\begin{figure}[!t]
\centering
\begin{subfigure}{0.49\textwidth}
\centering
\includegraphics[width=0.9\linewidth]{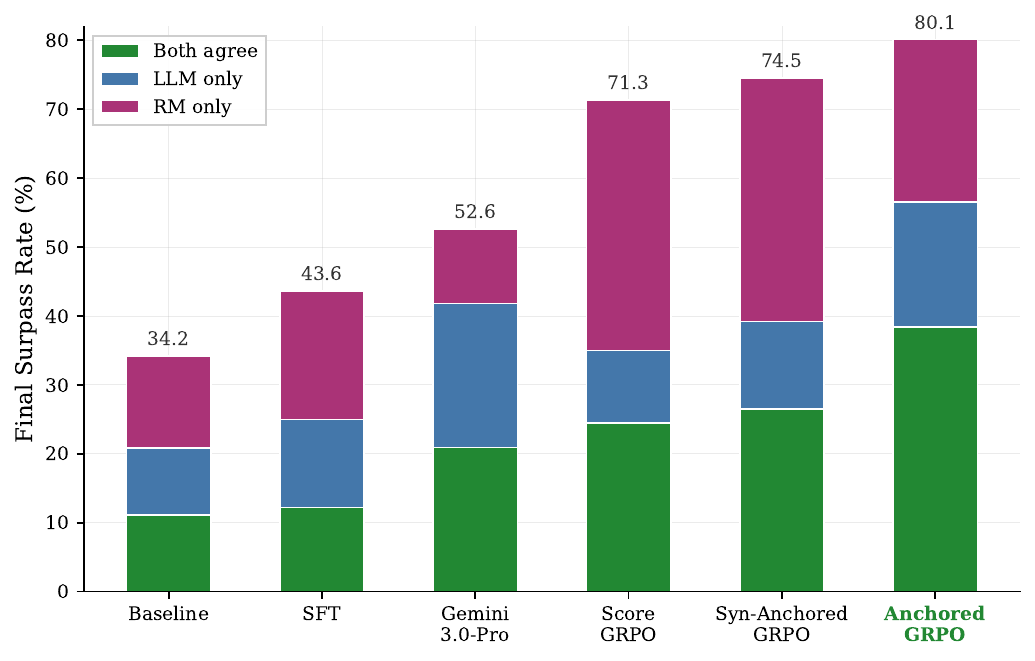}
\caption{Final Surpass decomposed by evaluator agreement.
Both = Valid $\wedge$ LLM $\wedge$ RM; LLM-only = Valid $\wedge$ LLM $\wedge \neg$RM;
RM-only = Valid $\wedge$ RM $\wedge \neg$LLM.}
\label{fig:agreement}
\end{subfigure}
\hfill
\begin{subfigure}{0.49\textwidth}
\centering
\includegraphics[width=0.9\linewidth]{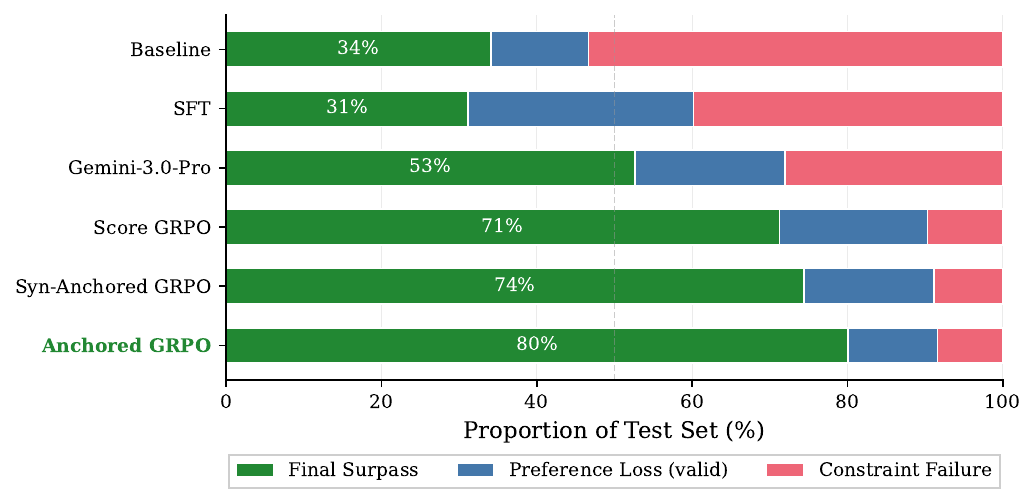}
\caption{Outcome decomposition: Final Surpass, valid-but-loses
(preference loss), invalid (constraint failure).
The baseline's failures are dominated by constraint violations
(53.3\%).}
\label{fig:error_decomposition}
\end{subfigure}
\caption*{}
\vspace{-0.7cm}
\label{fig:decomposition}
\end{figure}

Figure~\ref{fig:agreement} decomposes Final Surpass by evaluator agreement. Anchored GRPO achieves the highest rate of plans that win under both LLM and RM evaluation (38.4\%), indicating that its improvements are recognized across evaluation paradigms. \rev{This component is the Strict column of Table~\ref{tab:main_results}, where Anchored GRPO leads the next best system by 11.9 points.} In contrast, Score GRPO derives most of its Final Surpass from RM-only wins (36.3\% versus only 10.5\% LLM-only), while Gemini-3.0-Pro shows the opposite pattern with more LLM-only wins (20.9\%) than RM-only (10.8\%). The balanced agreement profile of Anchored GRPO \rev{suggests that its improvements do not come from gaming a single evaluator}.

\begin{revenv}
\subsection{Inference-time selection}
\label{subsec:extra_baselines}

\begin{table}[t]
\centering
\revcolor
\caption{\revcolor{}Inference-time selection and other baselines on TripTailor (703 requests). Best-of-8 selects among eight base-model samples per request. Valid$\wedge$RM counts valid plans that the reward model prefers over the reference.}
\label{tab:extra_baselines}
\small
\setlength{\tabcolsep}{4pt}
\begin{tabular}{@{}l ccccccc@{}}
\toprule
& Baseline & Final-plan & Best-of-8 & Best-of-8 & Anchored & Constraint- & Anchored \\
& (Qwen3-4B) & only SFT & + filter & + LLM rerank & DPO & only GRPO & GRPO \\
\midrule
Valid & 46.7 & 0.0 & 64.6 & 46.1 & 64.2 & 88.6 & \textbf{91.6} \\
RM win & 46.5 & 19.1 & 62.3 & 53.9 & 57.5 & 61.6 & \textbf{67.7} \\
Valid$\wedge$RM & 24.5 & 0.0 & 42.8 & 28.7 & 39.3 & 54.5 & \textbf{62.0} \\
\bottomrule
\end{tabular}
\vspace{-0.2cm}
\end{table}

We next ask whether choosing among more samples at inference time can match the trained model, and how much of the gain the gate provides on its own. Table~\ref{tab:extra_baselines} compares Anchored GRPO with the base model and five further baselines for these questions (Appendix~\ref{app:extra_baselines}). With a constraint filter, best-of-$N$ sampling from the base model reaches 64.6\% validity at $N=8$, which is the share of requests where at least one of the eight samples is valid. Reranking the same samples with an LLM judge lowers validity as $N$ grows, since the judge does not check the constraints. Anchored DPO uses the same comparison against the reference and learns offline from pairs of final plans, so the tool calls get no direct learning signal. It reaches 64.2\% validity. Final-plan-only SFT never produces a valid plan, since without tool calls it cannot ground entities in the sandbox. Constraint-only GRPO keeps the gate and the rule-based terms and drops the judge. It comes close to Anchored GRPO on validity but has a lower reward-model win rate, and this difference is what the anchored comparison adds. Anchored GRPO is significantly better than every baseline on all three measures (Appendix~\ref{app:extra_baselines}).
\end{revenv}

\subsection{Understanding the improvements}
\label{subsec:analysis}

To better understand where gains originate and whether they generalize across query types, we analyze the composition of outcomes and stratify by query characteristics \rev{(Appendix~\ref{app:stratification})}. Figure~\ref{fig:error_decomposition} categorizes the 703 test samples into three mutually exclusive outcomes: Final Surpass (valid and preferred by at least one evaluator), constraint failure (fails feasibility or rationality), and preference loss (valid but loses to reference on both evaluators). For the baseline, the dominant failure mode is constraint violation: 53.3\% of samples fail constraints, while only 12.5\% are valid but lose on preference.

Anchored GRPO reduces constraint failures from 53.3\% to 8.4\% while maintaining a similar preference loss rate (11.5\% versus 12.5\%). The 46-point improvement in Final Surpass thus comes primarily from learning to satisfy constraints, not from gaming preference evaluators. SFT shows intermediate constraint failure (39.8\%) \rev{and a higher preference loss than the baseline (16.5\% against 12.5\%), since its valid plans often do not beat the reference}. Score GRPO \rev{has a similar constraint failure rate} (9.7\%) but \rev{a} higher preference loss (19.1\%) than Anchored GRPO, consistent with its over-optimization for verifiable metrics. Finally, Anchored GRPO retains 87.1\% of baseline successes while converting 76.5\% of baseline failures (net $+323$ samples)\rev{, so few gains come at the expense of queries the baseline already solved}.

\rev{Anchored GRPO also makes more tool calls (8.73 against 5.78 per plan). In the trajectory analysis of Appendix~\ref{app:trajectory}, 46.6\% of baseline plans with 7 to 8 calls are valid, against 89.9\% for Anchored GRPO, so more calls alone do not explain the gain. At inference, neither the judge nor the anchor is used.}

\subsection{Evaluator robustness and human evaluation}
\label{subsec:evaluator_robustness}

Section~\ref{subsec:judge_biases} described our protocol for mitigating known LLM-as-a-judge biases. Here we empirically verify that improvements transfer beyond the training evaluation setup by testing with held-out rubrics the policy never encountered during optimization. The \emph{Paraphrased} rubric (Appendix~\ref{app:rubrics}) covers the same underlying dimensions as the training rubric but adopts user-centric framing, asking whether the plan addresses ``what the traveler specifically asked for''. The \emph{Balanced} rubric takes a deliberately orthogonal approach: it \rev{replaces the domain-specific criteria with} preference alignment, logical flow between activities, plan completeness, and overall recommendation quality. Evaluation with all rubrics follows the same debiasing protocol: aggregation across both judge families and both presentation orderings.

\begin{figure}[!t]
\centering
\includegraphics[width=0.74\textwidth]
{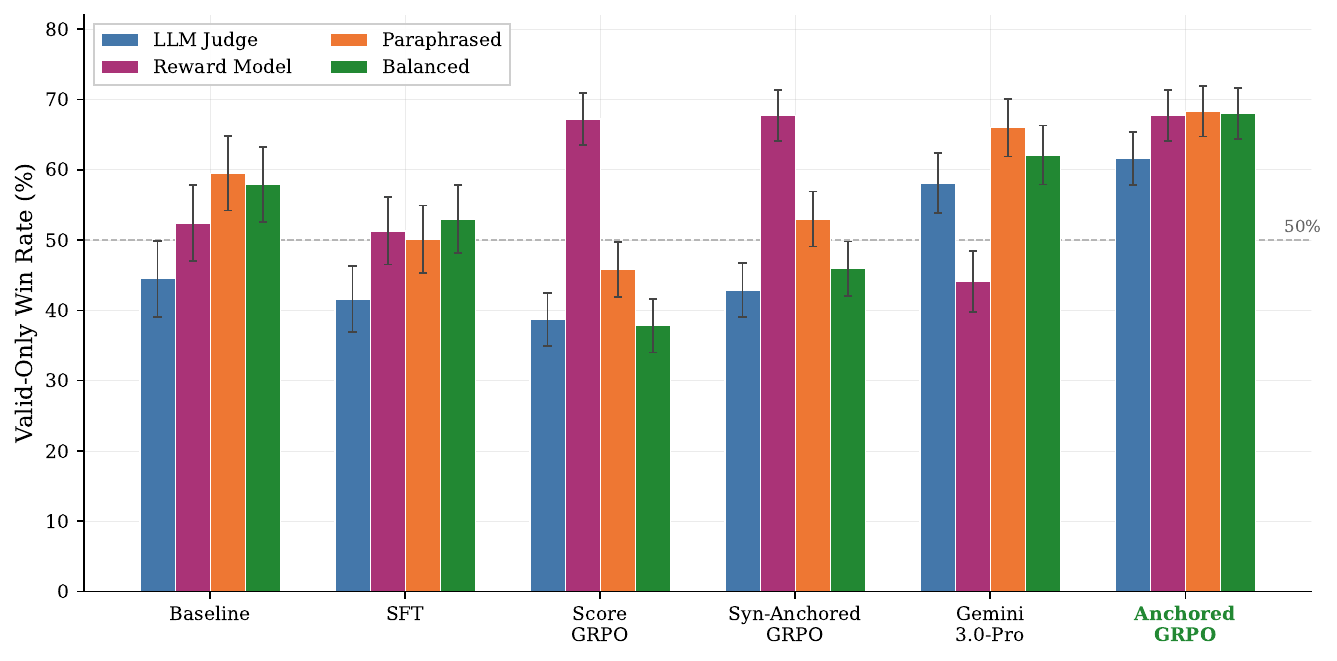}
\caption{Evaluator robustness: valid-only win rates (\%) across four evaluation conditions. Anchored GRPO achieves the highest win rate under all conditions, including held-out rubrics with different evaluation criteria\rev{, and ties with Syn-Anchored GRPO under the reward model}. Dashed line indicates 50\% (better than reference on average). \rev{For Anchored GRPO under the Paraphrased rubric, 223 samples are scored by one judge only.}}
\vspace{-0.3cm}
\label{fig:evaluator_robustness}
\end{figure}

Figure~\ref{fig:evaluator_robustness} shows that Anchored GRPO achieves the highest win rate under all four evaluation conditions\rev{, tied with Syn-Anchored GRPO under the reward model}. \rev{Under the three LLM-judge conditions, Gemini-3.0-Pro comes second and ahead of Syn-Anchored GRPO, and under the Paraphrased rubric it comes close to Anchored GRPO.} \rev{Improvements also} transfer to the Balanced rubric, which uses \rev{different} criteria \rev{from} training: Anchored GRPO achieves 68.0\% versus 62.1\% for Gemini-3.0-Pro. \rev{Among valid plans,} Score GRPO \rev{again has a high RM win rate (67.2\%) and a low LLM win rate (38.7\%), and its win rate stays low under both held-out rubrics. Without an anchor, optimization favors constraint satisfaction over holistic preference.}

\begin{table}[t]
\centering
\revcolor
\caption{\revcolor{}LLM win rate (\%) against the human reference under three judge configurations (Appendix~\ref{app:open_judges}).}
\label{tab:app_open_judges}
\small
\begin{tabular}{l ccc}
\toprule
Model & GPT-4o + Claude-4.5-Haiku & Llama-3.3-70B & Mistral-Small-3.2 \\
\midrule
Baseline (Qwen3-4B) & 45.4 & 33.0 & 31.7 \\
SFT (imputed traces) & 39.5 & 28.9 & 30.3 \\
Score GRPO & 38.5 & 27.5 & 22.8 \\
Syn-Anchored GRPO & 43.2 & 31.5 & 28.6 \\
Gemini-3.0-Pro & 59.6 & 38.2 & 36.7 \\
Anchored GRPO & \textbf{61.6} & \textbf{43.7} & \textbf{40.3} \\
\bottomrule
\end{tabular}
\end{table}

\rev{Syn-Anchored GRPO matches Anchored GRPO under the reward model but trails it under all three LLM-judge conditions, and the gap is largest under the orthogonal Balanced rubric.} This suggests that synthetic anchors may encode teacher-specific biases that transfer less than human-curated preferences. \rev{Anchored GRPO also has the highest win rate when a win requires a margin of 0.5 or 1.0 points (Appendix~\ref{app:margins}).} \rev{Re-scoring all systems with two open-weights judges, Llama-3.3-70B and Mistral-Small-3.2, lowers every system's win rate and keeps Anchored GRPO first and Gemini-3.0-Pro second under both (Table~\ref{tab:app_open_judges}). Under both open judges, the gap between Anchored GRPO and Gemini-3.0-Pro is larger than under the judges of Table~\ref{tab:main_results}.}

\begin{revenv}
In a human evaluation of three systems on the full test set (Appendix~\ref{app:human_eval}), seven professional annotators compared each plan with the human reference on the TripTailor rubric, with both plans unlabeled and in random order. The Anchored GRPO plans for this study come from an inference run made during development. With the human judgment in place of the automated preference term, Final Surpass is 16.9\% for Anchored GRPO, more than twice the baseline's 7.8\%, and on par with Gemini-3.0-Pro (16.1\%). Human raters are stricter than the automated evaluators and often give the two plans the same rating (in 56\% of comparisons), which lowers the win rates of all systems.
\end{revenv}

\subsection{Transfer to held-out benchmarks}
\label{subsec:transfer}

We subsequently test whether the skills learned on TripTailor transfer to planning tasks with different structure. We evaluate on three held-out benchmarks spanning different geographic scopes, constraint types, and task formats.

\textsc{TravelPlanner} \citep{xie2024travelplanner} requires US-centric, multi-city itineraries over three to seven days with flights, accommodations, driving, and explicit hard constraints. Unlike TripTailor's single-city focus, this benchmark tests coordination across multiple destinations. Evaluation is purely rule-based with no LLM judge. This benchmark is challenging: \citet{zhu2025planner} report that Qwen3-8B and Qwen3-32B achieve near-zero final pass rates (0\% and 0.6\% respectively), indicating that scale alone does not solve this task.

\textsc{NaturalPlan} \citep{zheng2024natural} evaluates constraint satisfaction across three scheduling tasks: Trip Planning (sequencing city visits given direct flight connectivity and timing constraints), Meeting Planning (maximizing meetings given locations and travel times), and Calendar Scheduling (finding available slots across attendees). This benchmark tests whether TripTailor training affects general constraint reasoning beyond tool-augmented planning.

$\tau^2$\textsc{-Bench} \citep{barres2025tau2} measures goal completion in simulated customer service environments where an agent engages in multi-turn dialogue with a user simulator while making tool calls to satisfy requests. We evaluate on the retail domain, which involves product returns, order modifications, and account management. This benchmark is substantially out-of-distribution: the task domain, tool types, and interaction pattern all differ from travel planning, testing whether general tool-calling competence transfers.

\begin{wraptable}{r}{0.53\textwidth}
\centering
\vspace{-0.28cm}
\caption{Transfer to held-out benchmarks (\%). Our model is trained exclusively on TripTailor; no target-domain data is used.}
\label{tab:transfer}
\small
\begin{tabular}{@{}lcc@{}}
\toprule
 & Baseline & Anchored GRPO \\
\midrule
\multicolumn{3}{@{}l}{\textit{\textsc{TravelPlanner}}} \\
\quad Final Pass Rate & 1.1 & \textbf{5.6} \\
\quad Hard Constraint Micro & 53.6 & \textbf{62.9} \\
\quad Hard Constraint Macro & 3.9 & \textbf{8.3} \\
\midrule
\multicolumn{3}{@{}l}{\textit{\textsc{NaturalPlan} (Exact Match)}} \\
\quad Trip Planning & 4.9 & 5.1 \\
\quad Meeting Planning & 16.8 & 16.7 \\
\quad Calendar Scheduling & 18.6 & 18.7 \\
\midrule
\multicolumn{3}{@{}l}{\textit{$\tau^2$\textsc{-Bench} (Retail)}} \\
\quad Pass@1& 39.0\,{\scriptsize$\pm$3.1} & \textbf{43.1}\,{\scriptsize$\pm$3.5} \\
\bottomrule
\end{tabular}
\vspace{-0.35cm}
\end{wraptable}

Table~\ref{tab:transfer} summarizes transfer performance. On \textsc{TravelPlanner}, Anchored GRPO improves Final Pass from 1.1\% to 5.6\%, a fivefold increase, with hard constraint micro improving by 9.3 percentage points \rev{and hard constraint macro rising from 3.9\% to 8.3\%}. Given that much larger models (Qwen3-8B and Qwen3-32B) achieve near-zero performance on this benchmark, this improvement is meaningful despite the low absolute numbers.

On \textsc{NaturalPlan}, performance is essentially unchanged across all three tasks (differences within 0.2 percentage points). \rev{TripTailor training improves tool-augmented itinerary planning and leaves pure constraint reasoning over static context unchanged.}

On $\tau^2$\textsc{-Bench}, we observe a modest improvement from 39.0\% to 43.1\% (+4.1 points). Due to the inherent stochasticity of this benchmark (LLM-based user simulator, multi-turn interaction), we run 10 independent trials per task and report the mean with standard error. The improvement suggests some transfer of general tool-calling competence to out-of-distribution domains.

\rev{Appendix~\ref{app:extended_transfer} adds two tool-planning benchmarks with tool inventories unrelated to travel and deterministic metrics, TaskBench \citep{shen2024taskbench} and UltraTool \citep{huang2024planning}. On the daily-life tools of TaskBench, Anchored GRPO is the only trained variant that improves edge-F1, the metric that checks dependencies between predicted tool calls, from 59.4 to 61.1. Anchored GRPO also improves all three UltraTool metrics, by 1.9 to 2.6 points.}

\subsection{When does anchored comparative feedback help?}
\label{subsec:scoping}

Our method applies in a specific regime defined by two axes: trace availability and objective specifiability. Standard methods handle three of the four cases: SFT + RLVR (traces, verifiable), SFT + RLAIF or DPO (traces, partial), and GRPO with verifier rewards alone (outcome-only, verifiable). \rev{Constraint-only GRPO illustrates the last by reaching 88.6\% validity without a judge (Table~\ref{tab:extra_baselines}), though its reward-model win rate is lower (61.6\% vs.\ 67.7\% for Anchored GRPO)\rev{, and so is the share of valid plans that the reward model prefers (54.5\% vs.\ 62.0\%)}.} Our method addresses the remaining case, outcome-only with partially specifiable objectives, beating SFT by \rev{36 points} of Final Surpass and Score GRPO by \rev{9}. It degrades when no high-quality references exist (synthetic anchors transfer worse under orthogonal rubrics; Section~\ref{subsec:evaluator_robustness}), when the judge does not reliably correlate with quality, or when held-out tasks exercise skills the training reward never reached (Section~\ref{subsec:transfer}). \rev{Our evidence comes from one training domain, and plan quality is measured mostly with LLM judges and a learned reward model. Appendix~\ref{app:limitations} discusses these and further limitations.}

\section{Conclusion}
We studied anchored comparative feedback for training tool-using planning agents from outcome-only supervision. On TripTailor, anchoring GRPO against human reference plans yields a 4B-parameter model that matches Gemini-3.0-Pro on preference metrics while nearly doubling \rev{the base model's} constraint satisfaction. The approach outperforms both trajectory-imputation baselines and non-anchored GRPO variants, and its improvements transfer across held-out judges, rubrics, a contrastively trained reward model, \rev{a human-rated version of the primary metric,} and held-out benchmarks. These results suggest that when high-quality outcomes exist but tool traces are unavailable, optimizing to surpass reference outcomes under a comparative judge can provide an effective training signal for learning transferable tool-using planners, offering a practical alternative to synthetic trajectory construction.

\bibliographystyle{plainnat}
\bibliography{bibliography}

@inproceedings{yao2022react,
  title={React: Synergizing reasoning and acting in language models},
  author={Yao, Shunyu and Zhao, Jeffrey and Yu, Dian and Du, Nan and Shafran, Izhak and Narasimhan, Karthik R and Cao, Yuan},
  booktitle={The eleventh international conference on learning representations},
  year={2022}
}

@article{schick2023toolformer,
  title={Toolformer: Language models can teach themselves to use tools},
  author={Schick, Timo and Dwivedi-Yu, Jane and Dess{\`\i}, Roberto and Raileanu, Roberta and Lomeli, Maria and Hambro, Eric and Zettlemoyer, Luke and Cancedda, Nicola and Scialom, Thomas},
  journal={Advances in Neural Information Processing Systems},
  volume={36},
  pages={68539--68551},
  year={2023}
}

@inproceedings{xie2024travelplanner,
author = {Xie, Jian and Zhang, Kai and Chen, Jiangjie and Zhu, Tinghui and Lou, Renze and Tian, Yuandong and Xiao, Yanghua and Su, Yu},
title = {TravelPlanner: a benchmark for real-world planning with language agents},
year = {2024},
publisher = {JMLR.org},
booktitle = {Proceedings of the 41st International Conference on Machine Learning},
articleno = {2246},
numpages = {24},
location = {Vienna, Austria},
series = {ICML'24}
}

@inproceedings{wang2025triptailor,
    title = "{T}rip{T}ailor: A Real-World Benchmark for Personalized Travel Planning",
    author = "Wang, Kaimin  and
      Shen, Yuanzhe  and
      Lv, Changze  and
      Zheng, Xiaoqing  and
      Huang, Xuanjing",
    editor = "Che, Wanxiang  and
      Nabende, Joyce  and
      Shutova, Ekaterina  and
      Pilehvar, Mohammad Taher",
    booktitle = "Findings of the Association for Computational Linguistics: ACL 2025",
    month = jul,
    year = "2025",
    address = "Vienna, Austria",
    publisher = "Association for Computational Linguistics",
    url = "https://aclanthology.org/2025.findings-acl.503/",
    doi = "10.18653/v1/2025.findings-acl.503",
    pages = "9705--9723",
    ISBN = "979-8-89176-256-5"
}

@article{qin2023toolllm,
  title={Toolllm: Facilitating large language models to master 16000+ real-world apis},
  author={Qin, Yujia and Liang, Shihao and Ye, Yining and Zhu, Kunlun and Yan, Lan and Lu, Yaxi and Lin, Yankai and Cong, Xin and Tang, Xiangru and Qian, Bill and others},
  journal={arXiv preprint arXiv:2307.16789},
  year={2023}
}

@inproceedings{li2023apibank,
    title = "{API}-Bank: A Comprehensive Benchmark for Tool-Augmented {LLM}s",
    author = "Li, Minghao  and
      Zhao, Yingxiu  and
      Yu, Bowen  and
      Song, Feifan  and
      Li, Hangyu  and
      Yu, Haiyang  and
      Li, Zhoujun  and
      Huang, Fei  and
      Li, Yongbin",
    editor = "Bouamor, Houda  and
      Pino, Juan  and
      Bali, Kalika",
    booktitle = "Proceedings of the 2023 Conference on Empirical Methods in Natural Language Processing",
    month = dec,
    year = "2023",
    address = "Singapore",
    publisher = "Association for Computational Linguistics",
    url = "https://aclanthology.org/2023.emnlp-main.187/",
    doi = "10.18653/v1/2023.emnlp-main.187",
    pages = "3102--3116"
}

@article{wang2025igpo,
  title={Information Gain-based Policy Optimization: A Simple and Effective Approach for Multi-Turn LLM Agents},
  author={Wang, Guoqing and Dai, Sunhao and Ye, Guangze and Gan, Zeyu and Yao, Wei and Deng, Yong and Wu, Xiaofeng and Ying, Zhenzhe},
  journal={arXiv preprint arXiv:2510.14967},
  year={2025}
}

@inproceedings{
instructgpt,
title={Training language models to follow instructions with human feedback},
author={Long Ouyang and Jeffrey Wu and Xu Jiang and Diogo Almeida and Carroll Wainwright and Pamela Mishkin and Chong Zhang and Sandhini Agarwal and Katarina Slama and Alex Gray and John Schulman and Jacob Hilton and Fraser Kelton and Luke Miller and Maddie Simens and Amanda Askell and Peter Welinder and Paul Christiano and Jan Leike and Ryan Lowe},
booktitle={Advances in Neural Information Processing Systems},
editor={Alice H. Oh and Alekh Agarwal and Danielle Belgrave and Kyunghyun Cho},
year={2022},
url={https://openreview.net/forum?id=TG8KACxEON}
}

@article{bai2022constitutional,
  title={Constitutional ai: Harmlessness from ai feedback},
  author={Bai, Yuntao and Kadavath, Saurav and Kundu, Sandipan and Askell, Amanda and Kernion, Jackson and Jones, Andy and Chen, Anna and Goldie, Anna and Mirhoseini, Azalia and McKinnon, Cameron and others},
  journal={arXiv preprint arXiv:2212.08073},
  year={2022}
}

@misc{
lee2024rlaif,
title={{RLAIF}: Scaling Reinforcement Learning from Human Feedback with {AI} Feedback},
author={Harrison Lee and Samrat Phatale and Hassan Mansoor and Kellie Ren Lu and Thomas Mesnard and Johan Ferret and Colton Bishop and Ethan Hall and Victor Carbune and Abhinav Rastogi},
year={2024},
url={https://openreview.net/forum?id=AAxIs3D2ZZ}
}

@inproceedings{JudgeMTBench,
author = {Zheng, Lianmin and Chiang, Wei-Lin and Sheng, Ying and Zhuang, Siyuan and Wu, Zhanghao and Zhuang, Yonghao and Lin, Zi and Li, Zhuohan and Li, Dacheng and Xing, Eric P. and Zhang, Hao and Gonzalez, Joseph E. and Stoica, Ion},
title = {Judging LLM-as-a-judge with MT-bench and Chatbot Arena},
year = {2023},
publisher = {Curran Associates Inc.},
address = {Red Hook, NY, USA},
booktitle = {Proceedings of the 37th International Conference on Neural Information Processing Systems},
articleno = {2020},
numpages = {29},
location = {New Orleans, LA, USA},
series = {NIPS '23}
}

@article{gu2024llmasajudgesurvey,
  title={A Survey on LLM-as-a-Judge},
  author={Gu, Jiawei and Jiang, Xuhui and Shi, Zhichao and Tan, Hexiang and Zhai, Xuehao and Xu, Chengjin and Li, Wei and Shen, Yinghan and Ma, Shengjie and Liu, Honghao and others},
  journal={arXiv preprint arXiv:2411.15594},
  year={2024}
}

@article{shao2024deepseekmath,
  title={Deepseekmath: Pushing the limits of mathematical reasoning in open language models},
  author={Shao, Zhihong and Wang, Peiyi and Zhu, Qihao and Xu, Runxin and Song, Junxiao and Bi, Xiao and Zhang, Haowei and Zhang, Mingchuan and Li, YK and Wu, Yang and others},
  journal={arXiv preprint arXiv:2402.03300},
  year={2024}
}

@inproceedings{
ye2025justice,
title={Justice or Prejudice? Quantifying Biases in {LLM}-as-a-Judge},
author={Jiayi Ye and Yanbo Wang and Yue Huang and Dongping Chen and Qihui Zhang and Nuno Moniz and Tian Gao and Werner Geyer and Chao Huang and Pin-Yu Chen and Nitesh V Chawla and Xiangliang Zhang},
booktitle={The Thirteenth International Conference on Learning Representations},
year={2025},
url={https://openreview.net/forum?id=3GTtZFiajM}
}

@misc{shi2025judgingjudgessystematicstudy,
      title={Judging the Judges: A Systematic Study of Position Bias in LLM-as-a-Judge}, 
      author={Lin Shi and Chiyu Ma and Wenhua Liang and Xingjian Diao and Weicheng Ma and Soroush Vosoughi},
      year={2025},
      eprint={2406.07791},
      archivePrefix={arXiv},
      primaryClass={cs.CL},
      url={https://arxiv.org/abs/2406.07791}, 
}

@inproceedings{thakur2025judging,
  title={Judging the judges: Evaluating alignment and vulnerabilities in llms-as-judges},
  author={Thakur, Aman Singh and Choudhary, Kartik and Ramayapally, Venkat Srinik and Vaidyanathan, Sankaran and Hupkes, Dieuwke},
  booktitle={Proceedings of the Fourth Workshop on Generation, Evaluation and Metrics (GEM$^2$)},
  pages={404--430},
  year={2025}
}

@inproceedings{wang-etal-2024-large-language-models-fair,
    title = "Large Language Models are not Fair Evaluators",
    author = "Wang, Peiyi  and
      Li, Lei  and
      Chen, Liang  and
      Cai, Zefan  and
      Zhu, Dawei  and
      Lin, Binghuai  and
      Cao, Yunbo  and
      Kong, Lingpeng  and
      Liu, Qi  and
      Liu, Tianyu  and
      Sui, Zhifang",
    editor = "Ku, Lun-Wei  and
      Martins, Andre  and
      Srikumar, Vivek",
    booktitle = "Proceedings of the 62nd Annual Meeting of the Association for Computational Linguistics (Volume 1: Long Papers)",
    month = aug,
    year = "2024",
    address = "Bangkok, Thailand",
    publisher = "Association for Computational Linguistics",
    url = "https://aclanthology.org/2024.acl-long.511/",
    doi = "10.18653/v1/2024.acl-long.511",
    pages = "9440--9450"
}

@inproceedings{chen-etal-2024-humans,
    title = "Humans or {LLM}s as the Judge? A Study on Judgement Bias",
    author = "Chen, Guiming Hardy  and
      Chen, Shunian  and
      Liu, Ziche  and
      Jiang, Feng  and
      Wang, Benyou",
    editor = "Al-Onaizan, Yaser  and
      Bansal, Mohit  and
      Chen, Yun-Nung",
    booktitle = "Proceedings of the 2024 Conference on Empirical Methods in Natural Language Processing",
    month = nov,
    year = "2024",
    address = "Miami, Florida, USA",
    publisher = "Association for Computational Linguistics",
    url = "https://aclanthology.org/2024.emnlp-main.474/",
    doi = "10.18653/v1/2024.emnlp-main.474",
    pages = "8301--8327"
}

@inproceedings{park-etal-2024-offsetbias,
    title = "{O}ffset{B}ias: Leveraging Debiased Data for Tuning Evaluators",
    author = "Park, Junsoo  and
      Jwa, Seungyeon  and
      Meiying, Ren  and
      Kim, Daeyoung  and
      Choi, Sanghyuk",
    editor = "Al-Onaizan, Yaser  and
      Bansal, Mohit  and
      Chen, Yun-Nung",
    booktitle = "Findings of the Association for Computational Linguistics: EMNLP 2024",
    month = nov,
    year = "2024",
    address = "Miami, Florida, USA",
    publisher = "Association for Computational Linguistics",
    url = "https://aclanthology.org/2024.findings-emnlp.57/",
    doi = "10.18653/v1/2024.findings-emnlp.57",
    pages = "1043--1067"
}

@inproceedings{raina-etal-2024-llm,
    title = "Is {LLM}-as-a-Judge Robust? Investigating Universal Adversarial Attacks on Zero-shot {LLM} Assessment",
    author = "Raina, Vyas  and
      Liusie, Adian  and
      Gales, Mark",
    editor = "Al-Onaizan, Yaser  and
      Bansal, Mohit  and
      Chen, Yun-Nung",
    booktitle = "Proceedings of the 2024 Conference on Empirical Methods in Natural Language Processing",
    month = nov,
    year = "2024",
    address = "Miami, Florida, USA",
    publisher = "Association for Computational Linguistics",
    url = "https://aclanthology.org/2024.emnlp-main.427/",
    doi = "10.18653/v1/2024.emnlp-main.427",
    pages = "7499--7517"
}

@inproceedings{
zheng2025cheating,
title={Cheating Automatic {LLM} Benchmarks: Null Models Achieve High Win Rates},
author={Xiaosen Zheng and Tianyu Pang and Chao Du and Qian Liu and Jing Jiang and Min Lin},
booktitle={The Thirteenth International Conference on Learning Representations},
year={2025},
url={https://openreview.net/forum?id=syThiTmWWm}
}

@inproceedings{
liu2025understanding,
title={Understanding R1-Zero-Like Training: A Critical Perspective},
author={Zichen Liu and Changyu Chen and Wenjun Li and Penghui Qi and Tianyu Pang and Chao Du and Wee Sun Lee and Min Lin},
booktitle={Second Conference on Language Modeling},
year={2025},
url={https://openreview.net/forum?id=5PAF7PAY2Y}
}

@article{copet2025cwm,
  title={CWM: An Open-Weights LLM for Research on Code Generation with World Models},
  author={Copet, Jade and Carbonneaux, Quentin and Cohen, Gal and Gehring, Jonas and Kahn, Jacob and Kossen, Jannik and Kreuk, Felix and McMilin, Emily and Meyer, Michel and Wei, Yuxiang and others},
  journal={arXiv preprint arXiv:2510.02387},
  year={2025}
}

@inproceedings{
yu2025dapo,
title={{DAPO}: An Open-Source {LLM} Reinforcement Learning System at Scale},
author={Qiying Yu and Zheng Zhang and Ruofei Zhu and Yufeng Yuan and Xiaochen Zuo and YuYue and Weinan Dai and Tiantian Fan and Gaohong Liu and Juncai Liu and LingJun Liu and Xin Liu and Haibin Lin and Zhiqi Lin and Bole Ma and Guangming Sheng and Yuxuan Tong and Chi Zhang and Mofan Zhang and Ru Zhang and Wang Zhang and Hang Zhu and Jinhua Zhu and Jiaze Chen and Jiangjie Chen and Chengyi Wang and Hongli Yu and Yuxuan Song and Xiangpeng Wei and Hao Zhou and Jingjing Liu and Wei-Ying Ma and Ya-Qin Zhang and Lin Yan and Yonghui Wu and Mingxuan Wang},
booktitle={The Thirty-ninth Annual Conference on Neural Information Processing Systems},
year={2025},
url={https://openreview.net/forum?id=2a36EMSSTp}
}

@article{zheng2024natural,
  title={Natural plan: Benchmarking llms on natural language planning},
  author={Zheng, Huaixiu Steven and Mishra, Swaroop and Zhang, Hugh and Chen, Xinyun and Chen, Minmin and Nova, Azade and Hou, Le and Cheng, Heng-Tze and Le, Quoc V and Chi, Ed H and others},
  journal={arXiv preprint arXiv:2406.04520},
  year={2024}
}

@misc{barres2025tau2,
      title={$\tau^2$-Bench: Evaluating Conversational Agents in a Dual-Control Environment}, 
      author={Victor Barres and Honghua Dong and Soham Ray and Xujie Si and Karthik Narasimhan},
      year={2025},
      eprint={2506.07982},
      archivePrefix={arXiv},
      primaryClass={cs.AI},
      url={https://arxiv.org/abs/2506.07982}, 
}

@article{zhu2025planner,
  title={Planner-r1: Reward shaping enables efficient agentic rl with smaller llms},
  author={Zhu, Siyu and Jiang, Yanbin and Sang, Hejian and Tang, Shao and Song, Qingquan and He, Biao and Jain, Rohit and Wang, Zhipeng and Geramifard, Alborz},
  journal={arXiv preprint arXiv:2509.25779},
  year={2025}
}

@article{rafailov2023direct,
  title={Direct preference optimization: Your language model is secretly a reward model},
  author={Rafailov, Rafael and Sharma, Archit and Mitchell, Eric and Manning, Christopher D and Ermon, Stefano and Finn, Chelsea},
  journal={Advances in neural information processing systems},
  volume={36},
  pages={53728--53741},
  year={2023}
}

@article{gurung2025learning,
  title={Learning to reason for long-form story generation},
  author={Gurung, Alexander and Lapata, Mirella},
  journal={arXiv preprint arXiv:2503.22828},
  year={2025}
}

@misc{xu2026unlockingimplicitexperiencesynthesizing,
      title={Unlocking Implicit Experience: Synthesizing Tool-Use Trajectories from Text}, 
      author={Zhihao Xu and Rumei Li and Jiahuan Li and Rongxiang Weng and Jingang Wang and Xunliang Cai and Xiting Wang},
      year={2026},
      eprint={2601.10355},
      archivePrefix={arXiv},
      primaryClass={cs.CL},
      url={https://arxiv.org/abs/2601.10355}, 
}

@inproceedings{
hu2022lora,
title={Lo{RA}: Low-Rank Adaptation of Large Language Models},
author={Edward J Hu and yelong shen and Phillip Wallis and Zeyuan Allen-Zhu and Yuanzhi Li and Shean Wang and Lu Wang and Weizhu Chen},
booktitle={International Conference on Learning Representations},
year={2022},
url={https://openreview.net/forum?id=nZeVKeeFYf9}
}

@article{zhao2025one,
  title={One token to fool llm-as-a-judge},
  author={Zhao, Yulai and Liu, Haolin and Yu, Dian and Kung, Sunyuan and Chen, Meijia and Mi, Haitao and Yu, Dong},
  journal={arXiv preprint arXiv:2507.08794},
  year={2025}
}

@inproceedings{huang-etal-2025-empirical,
    title = "An Empirical Study of {LLM}-as-a-Judge for {LLM} Evaluation: Fine-tuned Judge Model is not a General Substitute for {GPT}-4",
    author = "Huang, Hui  and
      Bu, Xingyuan  and
      Zhou, Hongli  and
      Qu, Yingqi  and
      Liu, Jing  and
      Yang, Muyun  and
      Xu, Bing  and
      Zhao, Tiejun",
    editor = "Che, Wanxiang  and
      Nabende, Joyce  and
      Shutova, Ekaterina  and
      Pilehvar, Mohammad Taher",
    booktitle = "Findings of the Association for Computational Linguistics: ACL 2025",
    month = jul,
    year = "2025",
    address = "Vienna, Austria",
    publisher = "Association for Computational Linguistics",
    url = "https://aclanthology.org/2025.findings-acl.306/",
    doi = "10.18653/v1/2025.findings-acl.306",
    pages = "5880--5895",
    ISBN = "979-8-89176-256-5"
}

@article{shen2024taskbench,
  title={Taskbench: Benchmarking large language models for task automation},
  author={Shen, Yongliang and Song, Kaitao and Tan, Xu and Zhang, Wenqi and Ren, Kan and Yuan, Siyu and Lu, Weiming and Li, Dongsheng and Zhuang, Yueting},
  journal={Advances in Neural Information Processing Systems},
  volume={37},
  pages={4540--4574},
  year={2024}
}

@inproceedings{huang2024planning,
  title={Planning, creation, usage: Benchmarking llms for comprehensive tool utilization in real-world complex scenarios},
  author={Huang, Shijue and Zhong, Wanjun and Lu, Jianqiao and Zhu, Qi and Gao, Jiahui and Liu, Weiwen and Hou, Yutai and Zeng, Xingshan and Wang, Yasheng and Shang, Lifeng and others},
  booktitle={Findings of the Association for Computational Linguistics: ACL 2024},
  pages={4363--4400},
  year={2024}
}

@article{xu2025pairwiserl,
  title={A unified pairwise framework for rlhf: Bridging generative reward modeling and policy optimization},
  author={Xu, Wenyuan and Zuo, Xiaochen and Xin, Chao and Yue, Yu and Yan, Lin and Wu, Yonghui},
  journal={arXiv preprint arXiv:2504.04950},
  year={2025}
}

@inproceedings{shi2026references,
 author = {Shi, Kejian and Liu, Yixin and Wang, Peifeng and Fabbri, Alexander and Joty, Shafiq and Cohan, Arman},
 booktitle = {International Conference on Learning Representations},
 editor = {C. Vondrick and B. Hariharan and C. Raffel and L. Pinto and D. Yang and A. Faust},
 pages = {3503--3542},
 title = {References Improve LLM Alignment in Non-Verifiable Domains},
 url = {https://proceedings.iclr.cc/paper_files/paper/2026/file/0721476d8b04a329a1c76145d328a2c5-Paper-Conference.pdf},
 volume = {2026},
 year = {2026}
}

@inproceedings{chen2024spin,
  title = 	 {Self-Play Fine-Tuning Converts Weak Language Models to Strong Language Models},
  author =       {Chen, Zixiang and Deng, Yihe and Yuan, Huizhuo and Ji, Kaixuan and Gu, Quanquan},
  booktitle = 	 {Proceedings of the 41st International Conference on Machine Learning},
  pages = 	 {6621--6642},
  year = 	 {2024},
  editor = 	 {Salakhutdinov, Ruslan and Kolter, Zico and Heller, Katherine and Weller, Adrian and Oliver, Nuria and Scarlett, Jonathan and Berkenkamp, Felix},
  volume = 	 {235},
  series = 	 {Proceedings of Machine Learning Research},
  month = 	 {21--27 Jul},
  publisher =    {PMLR},
  url = 	 {https://proceedings.mlr.press/v235/chen24j.html}
}

\newpage
\appendix

\section{Anchored GRPO algorithm}
\label{app:algorithm}

We provide additional details on the GRPO optimization procedure. The algorithm operates in an episodic setting where each episode consists of a planning request $x$ sampled from the dataset $\mathcal{D}$.

\subsection{Advantage computation}

For a group of $K$ trajectories $\{\tau^{(k)}\}_{k=1}^K$ sampled for a single request $x$, we compute rewards $R^{(k)} = R(\tau^{(k)})$ using the gated reward from Equation~\ref{eq:gated_reward}. GRPO forms within-group advantages by centering and normalizing:
\begin{align}
A^{(k)} &= \frac{R^{(k)} - \bar{R}}{\sigma_R + \rev{\delta}}, \\
\bar{R} &= \frac{1}{K}\sum_{j=1}^K R^{(j)}, \quad \sigma_R = \sqrt{\frac{1}{K}\sum_{j=1}^K (R^{(j)} - \bar{R})^2}. \nonumber
\end{align}
Dividing by the within-group standard deviation $\sigma_R$ stabilizes updates when reward variance differs across prompts\rev{, and a small constant $\delta$ avoids division by zero}.

\subsection{Policy update}

The policy is updated using a clipped surrogate objective:
\begin{equation}
\mathcal{L}(\theta) = \mathbb{E}\left[\sum_{k=1}^K \min\bigl( \rho^{(k)} A^{(k)}, \, \bar{\rho}^{(k)} A^{(k)} \bigr) \right],
\end{equation}
where $\bar{\rho}^{(k)} = \text{clip}(\rho^{(k)}, 1-\rev{\epsilon_{\text{low}}}, 1+\rev{\epsilon_{\text{high}}})$ and $\rho^{(k)} = \pi_\theta(\tau^{(k)} \mid x) / \pi_{\text{old}}(\tau^{(k)} \mid x)$ is the importance ratio. Following recent practice \citep{yu2025dapo}, we use asymmetric clipping with $\epsilon_{\text{low}} = 0.2$ and $\epsilon_{\text{high}} = 0.25$. We omit KL regularization against a reference policy, as recent work has found it unnecessary when clipping provides sufficient stability \citep{copet2025cwm}. We also avoid per-token length normalization; as noted by \citet{liu2025understanding}, dividing loss by trajectory length incentivizes longer outputs on harder problems.

\subsection{Training algorithm}

\begin{algorithm}[H]
\caption{Anchored GRPO}
\label{alg:anchored_grpo}
\begin{algorithmic}[1]
\REQUIRE Dataset $\mathcal{D}$, policy $\pi_\theta$, judge $J$, reference plans $\{\tilde{y}_x\}$, group size $K$
\STATE Initialize policy $\pi_\theta$ from pretrained checkpoint
\FOR{iteration $t = 1$ to $T$}
    \STATE Sample batch $\mathcal{B} = \{x_j\}_{j=1}^B \sim \mathcal{D}$
    \FOR{each $x_j \in \mathcal{B}$}
        \FOR{$k = 1$ to $K$}
            \STATE Generate trajectory: $\tau^{(k,j)} \sim \pi_\theta(\cdot \mid x_j)$ with tool execution
            \STATE Extract final plan: $y^{(k,j)} = y(\tau^{(k,j)})$
            \STATE Check constraints: $c^{(k,j)} = \mathcal{C}(\tau^{(k,j)})$
            \IF{$c^{(k,j)} = 1$}
                \STATE Query judge: $s^{(k,j)} = J(x_j, y^{(k,j)}, \tilde{y}_{x_j})$
                \STATE Compute reward: $R^{(k,j)} = r_{\text{pref}}(s^{(k,j)}) \rev{+ r_{\text{rule}}(\tau^{(k,j)})}$
            \ELSE
                \STATE Set reward: $R^{(k,j)} = 0$
            \ENDIF
        \ENDFOR
        \STATE Compute advantages $\{A^{(k,j)}\}_{k=1}^K$ via within-group normalization
    \ENDFOR
    \STATE Update policy: $\theta \leftarrow \theta \rev{+} \eta \nabla_\theta \mathcal{L}(\theta)$
\ENDFOR
\end{algorithmic}
\end{algorithm}

\section{Data preparation}
\label{app:data_preparation}

The TripTailor training set provides human-curated itineraries \rev{as} free-form narrative text. Since our method requires structured plans for both training and evaluation, we convert these narratives to JSON using Gemini-3.0-Pro. This is a straightforward extraction task: the model structures the existing information (hotels, restaurants, attractions, transportation, timings) into our fixed JSON schema without adding or removing content. We manually verified a sample of conversions to confirm fidelity to the original plans.

\section{Constraint definitions}
\label{app:constraints}

The hard-gated reward requires all constraints to pass before a trajectory receives any reward. We define two constraint categories:

\paragraph{Feasibility constraints} verify structural validity:
\begin{itemize}
    \item \textbf{Within Sandbox}: All entity IDs (hotels, restaurants, attractions) must exist in the TripTailor database.
    \item \textbf{Complete Information}: All required fields must be present (hotel for each night, meals for each day, at least one attraction per day).
\end{itemize}

\paragraph{Rationality constraints} verify semantic correctness:
\begin{itemize}
    \item \textbf{Budget}: Total plan cost (accommodation + meals + attractions + transportation) must not exceed the user's specified budget.
    \item \textbf{Restaurant Diversity (DivRest)}: No restaurant may appear more than once across the entire itinerary.
    \item \textbf{Attraction Diversity (DivAttr)}: No attraction may appear more than once across the entire itinerary.
    \item \textbf{Meal Prices}: Restaurant prices must fall within the user's requested price tier (e.g., budget, moderate, upscale).
    \item \textbf{Visit Duration (VisDur)}: Time allocated to each attraction must fall within its recommended duration range from the database.
\end{itemize}

A trajectory passes the constraint gate ($\mathcal{C}(\tau) = 1$) if and only if all seven sub-constraints are satisfied. During training, constraint checking is performed programmatically against the sandbox database, providing a fully reproducible and deterministic signal.

\begin{revenv}
\subsection{Reward terms}
\label{app:reward_terms}

Table~\ref{tab:app_reward_terms} lists the terms of the training reward for feasible plans. Equation~\ref{eq:gated_reward} writes this reward with all weights divided by 7, so that $r_{\text{pref}}$ has weight 1. GRPO normalizes rewards within each group, so this rescaling does not change the advantages. Score GRPO and Syn-Anchored GRPO use the same terms and weights. Score GRPO replaces $r_{\text{pref}}$ with the pointwise judge score, and Syn-Anchored GRPO compares against synthetic references. Constraint-only GRPO (Appendix~\ref{app:extra_baselines}) keeps the gate and $r_{\text{rule}}$ and drops $r_{\text{pref}}$.

\begin{table}[h]
\centering
\revcolor
\caption{\revcolor{}Terms of the training reward for feasible plans and their weights.}
\label{tab:app_reward_terms}
\small
\begin{tabular}{lc}
\toprule
Term & Weight \\
\midrule
Anchored preference $r_{\text{pref}}$ & 7 \\
\midrule
Entity accuracy & 5 \\
Route efficiency & 3 \\
Within budget & 2 \\
Transport validity & 1 \\
Activity count & 1 \\
Day coverage & 1 \\
Diverse restaurants & 1 \\
Diverse attractions & 1 \\
Reasonable meal prices & 1 \\
Visit duration & 1 \\
\bottomrule
\end{tabular}
\end{table}
\end{revenv}

\section{Reward model training}
\label{app:rm_training}

We train a reward model (RM) following the architecture and procedure of \citet{wang2025triptailor}. The RM is a Qwen2.5-1.5B-Instruct model fine-tuned on pairwise preference data. Following TripTailor, training pairs are constructed by treating the real human itinerary as the positive sample for each query; negative samples are obtained by retrieving a different query with high TF-IDF similarity and using its corresponding itinerary. This contrastive setup teaches the RM to distinguish plans that match user preferences from plausible but misaligned alternatives. We reuse the code from the official TripTailor benchmark implementation\footnote{\href{https://github.com/swxkfm/TripTailor}{https://github.com/swxkfm/TripTailor}}.

To match our evaluation setting, we adapt the RM to our JSON output format. TripTailor's original RM was trained on free-form narrative plans; we instead render JSON plans to natural language using the same deterministic template applied during LLM evaluation. With this ``narrativized'' format, the RM sees the same textual representation as the LLM judges, and the original training procedure stays unchanged. We use identical hyperparameters to \citet{wang2025triptailor}: learning rate $1 \times 10^{-5}$, batch size 4, maximum sequence length 4096, weight decay 0.01, and 2 training epochs.

\section{Implementation details}
\label{app:implementation}

\subsection{Training configuration}

Table~\ref{tab:app_grpo_config} summarizes the GRPO training configuration. We use LoRA \citep{hu2022lora} for parameter-efficient fine-tuning, targeting all attention and MLP projection layers.

\begin{table}[t]
\centering
\caption{GRPO training configuration.}
\label{tab:app_grpo_config}
\small
\begin{tabular}{ll}
\toprule
\textbf{Parameter} & \textbf{Value} \\
\midrule
\multicolumn{2}{l}{\textit{Model}} \\
Base model & Qwen3-4B-Instruct\rev{-2507} \\
LoRA rank / alpha & 64 / 128 \\
LoRA dropout & 0.05 \\
Target modules & All attention + MLP projections \\
Precision & BF16 \\
\midrule
\multicolumn{2}{l}{\textit{Optimization}} \\
Learning rate & 2.0e-6 \\
Weight decay & 0.01 \\
Adam betas & (0.9, 0.95) \\
Global batch size & 128 \\
\midrule
\multicolumn{2}{l}{\textit{GRPO}} \\
Group size (K) & 8 \\
PPO epochs & 4 \\
Gamma / Lambda & 1.0 / 0.95 \\
KL regularization & None \\
Advantage normalization & By std \\
\midrule
\multicolumn{2}{l}{\textit{Sequence lengths}} \\
Max prompt length & 1,792 tokens \\
Max response length & 8,192 tokens \\
\bottomrule
\end{tabular}
\end{table}

Table~\ref{tab:app_sft_config} summarizes the SFT configuration used for the trajectory imitation baseline.

\begin{table}[t]
\centering
\caption{SFT training configuration.}
\label{tab:app_sft_config}
\small
\begin{tabular}{ll}
\toprule
\textbf{Parameter} & \textbf{Value} \\
\midrule
Base model & Qwen3-4B-Instruct\rev{-2507} \\
LoRA rank / alpha & 32 / 64 \\
Target modules & All linear layers \\
Precision & BF16 \\
Learning rate & 5.0e-5 \\
LR scheduler & Cosine with 3\% warmup \\
Weight decay & 0.01 \\
Gradient clipping & 1.0 \\
Global batch size & 128 \\
Max sequence length & 5,120 tokens \\
Epochs & 6 \\
\bottomrule
\end{tabular}
\end{table}

\subsection{Hardware and runtime}

All experiments \rev{with Qwen3-4B-Instruct-2507} were conducted on a single node with 8 NVIDIA A100-SXM4-40GB GPUs using FSDP (Fully Sharded Data Parallel). \rev{Training the reported Anchored GRPO model took 31.4 hours on this node (251 GPU-hours). The training judge was called 22,018 times on training rollouts, since only rollouts that pass the gate are judged.} SFT training completed in approximately 6 hours. Inference used vLLM with tensor parallelism.

\subsection{Inference configuration}

During evaluation, we use the following generation parameters:
\begin{itemize}[nosep,leftmargin=*]
    \item Engine: vLLM
    \item Temperature: 0.7
    \item Top-p: 1.0
    \item Repetition penalty: 1.0
    \item Max output tokens: 16,384
\end{itemize}

\section{Data processing}
\label{app:data_processing}

\subsection{Output schema}

All models output structured plans in the JSON schema shown in Figure~\ref{fig:json_schema}. Plans are validated against this schema before evaluation; malformed outputs are marked as constraint failures.

\begin{figure}[!htbp]
\begin{lstlisting}[style=json]
{
  "hotel": [{
    "day": int,
    "name": string,
    "price_per_night": float
  }],
  "transportation": [{
    "day": int,
    "mode": "Train" | "Flight",
    "route": string,
    "number": string,
    "time": "HH:MM-HH:MM",
    "price": float
  }],
  "itinerary": {
    "day_1": [{
      "time": "HH:MM-HH:MM",
      "action": "sightseeing" | "dining",
      "location": string,
      "price": float
    }], ...
  }
}
\end{lstlisting}
\caption{JSON output schema. Each plan specifies accommodations, transportation (outbound and return), and a day-by-day itinerary of activities.}
\label{fig:json_schema}
\end{figure}

\subsection{Narrative conversion}

TripTailor's training set provides human-curated itineraries as free-form narrative text. We convert these to structured JSON using Gemini-3.0-Pro with temperature 0.0 and a few-shot prompt containing two extraction examples. We manually verified a sample of conversions to confirm fidelity.

\subsection{Plan narrativization for evaluation}

For LLM judge evaluation, JSON plans are rendered to natural language via a deterministic template. Both model and reference plans are formatted identically, producing sections for accommodation, transportation, and day-by-day activities with times and prices. Judges therefore compare content and not formatting.

\section{SFT baseline: trajectory imputation}
\label{app:sft_imputation}

The SFT baseline requires tool-call trajectories, but TripTailor provides only final plans without intermediate traces. We reconstruct trajectories by imputing the tool calls that would produce the plan's entities.

\paragraph{Imputation procedure.}
Given a final plan, we generate tool calls in a fixed order: (1) outbound transportation search, (2) attractions search, (3) accommodations search, (4) restaurants search, (5) return transportation search. Tool arguments are inferred from the plan and query metadata:

\begin{itemize}[nosep,leftmargin=*]
    \item \textbf{Transport mode}: Inferred from plan's \texttt{mode} field (Train or Flight).
    \item \textbf{Hotel category}: Inferred from price per night: Economy ($<$\yen200), Midscale ($<$\yen400), Upscale ($<$\yen800), Luxury ($\geq$\yen800).
    \item \textbf{Meal price range}: From user query's stated preference.
    \item \textbf{Cities}: From query metadata.
\end{itemize}

\paragraph{Tool responses.}
Tool responses are generated by querying the TripTailor sandbox database. Tool outputs include the exact entities from the reference plan (oracle items, placed first) alongside distractor items sampled uniformly at random from the same destination city. We include 4 hotel distractors, 12 attraction distractors, and 6 restaurant distractors per response. A deterministic per-sample seed based on query identifier and destination makes the imputation reproducible.

This oracle reconstruction gives SFT the best possible chance: the imputed trajectories are correct by construction and lead directly to valid plans. Despite this advantage, SFT underperforms Anchored GRPO, demonstrating the value of preference-based optimization over imitation.

\section{Tool definitions}
\label{app:tools}

Table~\ref{tab:app_tools} describes the five tools for querying the TripTailor sandbox database. Results are shuffled to provide variety.

\begin{table}[t]
\centering
\caption{Available tools. *Required parameters.}
\label{tab:app_tools}
\small
\begin{tabular}{@{}ll@{}}
\toprule
\textbf{Tool} & \textbf{Parameters} \\
\midrule
\texttt{search\_flights} & origin*, destination*, \\
\textit{Flights by day of week} & departure\_date, max\_results \\
\midrule
\texttt{search\_trains} & origin*, destination*, \\
\textit{Train schedules} & departure\_date, max\_results \\
\midrule
\texttt{search\_accommodations} & city*, hotel\_cost, \\
\textit{Hotels by price tier} & sample\_num \\
\midrule
\texttt{search\_attractions} & city*, sample\_num \\
\textit{Tourist sites \& POIs} & \\
\midrule
\texttt{search\_restaurants} & city*, meal\_price\_min, \\
\textit{Dining by price/location} & meal\_price\_max, top\_n \\
\bottomrule
\end{tabular}
\end{table}

All tools return results from the TripTailor sandbox CSV databases, which contain real points of interest across multiple Chinese cities. Search results are shuffled to provide variety, preventing the model from memorizing fixed orderings.

\section{System prompt}
\label{app:system_prompt}

The following system prompt is used for both training and inference:

\begin{tcolorbox}[breakable, colback=gray!5,colframe=gray!50,title=System Prompt,fonttitle=\small\bfseries]
\small
\texttt{/no\_think}

You are a travel planner. Follow these steps:

\textbf{Step 1}: Search for transportation (outbound and return). Use \texttt{search\_trains} for short distances, \texttt{search\_flights} for longer distances.

\textbf{Step 2}: Search for hotels in the destination city

\textbf{Step 3}: Search for attractions

\textbf{Step 4}: Search for restaurants

\textbf{Step 5}: Output your final plan as JSON

\textbf{Output Rules}:
\begin{itemize}[nosep,leftmargin=*]
    \item Transportation: Exactly 2 entries (outbound Day 1, return last day)
    \item Hotel: Use exact name and price from search results
    \item Itinerary: 2-4 activities per day, use exact names from searches
    \item Budget: Total cost should not exceed user's budget
\end{itemize}

Output ONLY valid JSON in the specified format. No markdown or explanations.
\end{tcolorbox}

The \texttt{/no\_think} prefix disables chain-of-thought reasoning tokens, so the model emits tool calls and the final plan directly without interleaved reasoning.

\section{Statistical significance}
\label{app:pairwise}

We assess statistical significance of the comparisons reported in
Section~\ref{subsec:mainresults} using paired bootstrap resampling on
the TripTailor test set ($N=703$, $B=10000$ resamples). For each
resample, we draw 703 query indices with replacement and recompute
every method's metrics on the resampled subset; pairing on query
index controls for query-level variation in
difficulty and reference quality. We report bias-corrected percentile
95\% confidence intervals for both per-model metrics and pairwise
differences, plus two-sided bootstrap $p$-values for the pairwise
tests.

\subsection{Per-model confidence intervals}
\label{app:per_model_ci}

Table~\ref{tab:app_per_model_ci} reports bootstrap 95\% CIs for each
method on the six headline metrics: Feasibility Macro (all feasibility
sub-constraints satisfied), Rationality Macro (all rationality
sub-constraints satisfied), LLM and RM preference win rates against
the human reference, the composite Valid metric (Feasibility
$\wedge$ Rationality), and Final Surpass (Valid $\wedge$ (LLM
$\vee$ RM)).

\begin{table}[!h]
\centering
\small
\caption{Per-model bootstrap 95\% CIs on the TripTailor test set
($N=703$, $B=10000$ resamples). All values in percent. Point
estimates appear in Table~\ref{tab:main_results}.}
\label{tab:app_per_model_ci}
\begin{tabular}{lcccccc}
\toprule
Model & Feas Mac. & Rat Mac. & LLM & RM & Valid & Final Surp. \\
\midrule
Baseline           & [93.9, 96.9] & [43.8, 51.2] & [41.7, 49.1] & [42.8, 50.1] & [43.0, 50.5] & [30.7, 37.7] \\
SFT                & [96.7, 98.9] & [56.5, 63.9] & [35.8, 43.1] & [44.8, 52.2] & [56.5, 63.9] & [40.0, 47.4] \\
Score GRPO         & [90.2, 94.2] & [96.7, 98.9] & [34.9, 42.1] & [62.7, 69.7] & [88.1, 92.5] & [67.9, 74.7] \\
Syn-Anch.\ GRPO    & [97.3, 99.1] & [90.3, 94.3] & [39.5, 46.9] & [64.6, 71.6] & [89.0, 93.2] & [71.1, 77.5] \\
Gemini-3.0-Pro     & [89.6, 93.7] & [71.4, 77.8] & [55.9, 63.2] & [40.4, 47.8] & [68.6, 75.4] & [48.9, 56.3] \\
Anchored GRPO      & [95.2, 97.9] & [92.7, 96.0] & [57.9, 65.1] & [64.3, 71.1] & [89.5, 93.6] & [77.1, 82.9] \\
\bottomrule
\end{tabular}
\end{table}

\subsection{Pairwise comparisons across all metrics}
\label{app:pairwise_full}

Tables~\ref{tab:app_pairwise_feasmacro}--\ref{tab:app_pairwise_final}
report paired-bootstrap 95\% CIs for the difference
$\Delta = \text{(row)} - \text{(column)}$ across the five core
metrics. Significance markers indicate $p$-values from two-sided
bootstrap tests: $^{*}p<0.05$, $^{**}p<0.01$, $^{***}p<0.001$.
Negative values indicate that the row method scores lower than the
column method on that metric; positive values indicate the row method
scores higher.

\begin{table}[!h]
\centering
\scriptsize
\caption{Paired-bootstrap 95\% CIs for the difference
$\Delta = \text{(row)} - \text{(column)}$ on \textbf{Feasibility
Macro} ($N=703$, $B=10000$ paired resamples). Values are
percentage points. Stars indicate two-sided bootstrap $p$:
$^{*}p<0.05$, $^{**}p<0.01$, $^{***}p<0.001$.}
\label{tab:app_pairwise_feasmacro}
\resizebox{\textwidth}{!}{%
\begin{tabular}{lccccc}
\toprule
 & SFT & Score GRPO & Syn-Anchored GRPO & Gemini-3.0-Pro & Anchored GRPO \\
\midrule
Baseline & -2.4 [-4.3, -0.6]$^{*}$ & +3.3 [+1.0, +5.5]$^{**}$ & -2.8 [-4.6, -1.1]$^{**}$ & +3.7 [+1.3, +6.1]$^{**}$ & -1.1 [-3.0, +0.7] \\
SFT &  & +5.7 [+3.6, +8.0]$^{***}$ & -0.4 [-1.7, +0.9] & +6.1 [+3.8, +8.5]$^{***}$ & +1.3 [-0.4, +3.0] \\
Score GRPO &  &  & -6.1 [-8.3, -4.1]$^{***}$ & +0.4 [-2.4, +3.3] & -4.4 [-6.4, -2.6]$^{***}$ \\
Syn-Anchored GRPO &  &  &  & +6.5 [+4.3, +8.8]$^{***}$ & +1.7 [+0.4, +3.1]$^{*}$ \\
Gemini-3.0-Pro &  &  &  &  & -4.8 [-7.3, -2.4]$^{***}$ \\
\bottomrule
\end{tabular}}
\end{table}

\begin{table}[!h]
\centering
\scriptsize
\caption{Paired-bootstrap 95\% CIs for the difference
$\Delta = \text{(row)} - \text{(column)}$ on \textbf{Rationality
Macro} ($N=703$, $B=10000$ paired resamples). Values are
percentage points. Stars indicate two-sided bootstrap $p$:
$^{*}p<0.05$, $^{**}p<0.01$, $^{***}p<0.001$.}
\label{tab:app_pairwise_ratmacro}
\resizebox{\textwidth}{!}{%
\begin{tabular}{lccccc}
\toprule
 & SFT & Score GRPO & Syn-Anchored GRPO & Gemini-3.0-Pro & Anchored GRPO \\
\midrule
Baseline & -12.7 [-17.5, -7.8]$^{***}$ & -50.4 [-54.1, -46.5]$^{***}$ & -44.8 [-48.6, -41.0]$^{***}$ & -27.2 [-31.7, -22.5]$^{***}$ & -46.9 [-50.8, -43.0]$^{***}$ \\
SFT &  & -37.7 [-41.5, -33.9]$^{***}$ & -32.1 [-36.0, -28.3]$^{***}$ & -14.5 [-19.1, -10.0]$^{***}$ & -34.3 [-38.1, -30.4]$^{***}$ \\
Score GRPO &  &  & +5.5 [+3.7, +7.5]$^{***}$ & +23.2 [+19.8, +26.6]$^{***}$ & +3.4 [+1.8, +5.1]$^{***}$ \\
Syn-Anchored GRPO &  &  &  & +17.6 [+13.9, +21.5]$^{***}$ & -2.1 [-4.3, +0.0] \\
Gemini-3.0-Pro &  &  &  &  & -19.8 [-23.3, -16.2]$^{***}$ \\
\bottomrule
\end{tabular}}
\end{table}

\begin{table}[!h]
\centering
\scriptsize
\caption{Paired-bootstrap 95\% CIs for the difference
$\Delta = \text{(row)} - \text{(column)}$ on \textbf{LLM win rate}
($N=703$, $B=10000$ paired resamples). Values are percentage
points. Stars indicate two-sided bootstrap $p$: $^{*}p<0.05$,
$^{**}p<0.01$, $^{***}p<0.001$.}
\label{tab:app_pairwise_llm}
\resizebox{\textwidth}{!}{%
\begin{tabular}{lccccc}
\toprule
 & SFT & Score GRPO & Syn-Anchored GRPO & Gemini-3.0-Pro & Anchored GRPO \\
\midrule
Baseline & +5.8 [+1.3, +10.4]$^{*}$ & +6.8 [+2.7, +11.1]$^{**}$ & +2.1 [-2.0, +6.1] & -14.2 [-18.8, -9.5]$^{***}$ & -16.2 [-20.2, -12.1]$^{***}$ \\
SFT &  & +1.0 [-3.6, +5.7] & -3.7 [-8.3, +1.0] & -20.1 [-24.3, -15.6]$^{***}$ & -22.0 [-26.7, -17.4]$^{***}$ \\
Score GRPO &  &  & -4.7 [-8.5, -0.7]$^{*}$ & -21.1 [-25.5, -16.6]$^{***}$ & -23.0 [-26.9, -19.2]$^{***}$ \\
Syn-Anchored GRPO &  &  &  & -16.4 [-20.8, -11.8]$^{***}$ & -18.3 [-22.2, -14.7]$^{***}$ \\
Gemini-3.0-Pro &  &  &  &  & -2.0 [-6.5, +2.4] \\
\bottomrule
\end{tabular}}
\end{table}

\begin{table}[!h]
\centering
\scriptsize
\caption{Paired-bootstrap 95\% CIs for the difference
$\Delta = \text{(row)} - \text{(column)}$ on \textbf{RM win rate}
($N=703$, $B=10000$ paired resamples). Values are percentage
points. Stars indicate two-sided bootstrap $p$: $^{*}p<0.05$,
$^{**}p<0.01$, $^{***}p<0.001$.}
\label{tab:app_pairwise_rm}
\resizebox{\textwidth}{!}{%
\begin{tabular}{lccccc}
\toprule
 & SFT & Score GRPO & Syn-Anchored GRPO & Gemini-3.0-Pro & Anchored GRPO \\
\midrule
Baseline & -2.0 [-6.5, +2.4] & -19.8 [-23.8, -15.8]$^{***}$ & -21.6 [-25.5, -17.8]$^{***}$ & +2.4 [-2.3, +7.0] & -21.2 [-25.9, -16.5]$^{***}$ \\
SFT &  & -17.8 [-22.5, -13.2]$^{***}$ & -19.6 [-24.0, -15.1]$^{***}$ & +4.4 [+0.1, +8.8]$^{*}$ & -19.2 [-23.9, -14.5]$^{***}$ \\
Score GRPO &  &  & -1.8 [-5.3, +1.6] & +22.2 [+17.6, +26.7]$^{***}$ & -1.4 [-5.7, +2.8] \\
Syn-Anchored GRPO &  &  &  & +24.0 [+19.6, +28.4]$^{***}$ & +0.4 [-3.8, +4.6] \\
Gemini-3.0-Pro &  &  &  &  & -23.6 [-28.2, -19.2]$^{***}$ \\
\bottomrule
\end{tabular}}
\end{table}

\begin{table}[!h]
\centering
\scriptsize
\caption{Paired-bootstrap 95\% CIs for the difference
$\Delta = \text{(row)} - \text{(column)}$ on \textbf{Final Surpass}
($N=703$, $B=10000$ paired resamples). Values are percentage
points. Stars indicate two-sided bootstrap $p$: $^{*}p<0.05$,
$^{**}p<0.01$, $^{***}p<0.001$.}
\label{tab:app_pairwise_final}
\resizebox{\textwidth}{!}{%
\begin{tabular}{lccccc}
\toprule
 & SFT & Score GRPO & Syn-Anchored GRPO & Gemini-3.0-Pro & Anchored GRPO \\
\midrule
Baseline & -9.5 [-14.2, -4.7]$^{***}$ & -37.1 [-41.5, -32.4]$^{***}$ & -40.3 [-44.2, -36.1]$^{***}$ & -18.5 [-23.3, -13.5]$^{***}$ & -45.9 [-50.2, -41.5]$^{***}$ \\
SFT &  & -27.6 [-32.3, -22.8]$^{***}$ & -30.7 [-35.3, -26.0]$^{***}$ & -9.0 [-13.7, -4.1]$^{***}$ & -36.4 [-41.0, -31.7]$^{***}$ \\
Score GRPO &  &  & -3.1 [-7.1, +0.9] & +18.6 [+13.7, +23.3]$^{***}$ & -8.8 [-12.9, -4.8]$^{***}$ \\
Syn-Anchored GRPO &  &  &  & +21.8 [+16.9, +26.5]$^{***}$ & -5.7 [-9.4, -2.0]$^{**}$ \\
Gemini-3.0-Pro &  &  &  &  & -27.5 [-32.0, -22.8]$^{***}$ \\
\bottomrule
\end{tabular}}
\end{table}

\subsection{Summary of statistical findings}

\rev{Anchored GRPO's Final Surpass is significantly higher than that of every other method, at $p<0.01$ against Syn-Anchored GRPO and at $p<0.001$ against all others. On LLM win rate, its difference to Gemini-3.0-Pro (2.0 points) is not significant. Score GRPO is significantly higher than Anchored GRPO on rationality macro (by 3.4 points) and significantly lower on LLM win rate (by 23.0 points) and on Final Surpass (by 8.8 points), all at $p<0.001$. Under Strict Final Surpass (Table~\ref{tab:main_results}), Anchored GRPO is ahead of every other system at $p<0.001$, and its margins over Score GRPO and Syn-Anchored GRPO grow from 8.8 and 5.7 points to 13.9 and 11.9 points.}

\section{Detailed constraint analysis}
\label{app:constraint_analysis}

We provide detailed breakdowns of constraint satisfaction to complement the aggregate results in the main paper.

\subsection{Sub-constraint failure rates}

Table~\ref{tab:app_subconstraint_failures} shows the percentage of the 703 test samples failing each individual constraint. The baseline struggles most with visit duration (33.1\% failure rate) and restaurant diversity (22.3\% failure rate). These two constraints account for the majority of rationality failures. Anchored GRPO reduces failure rates across all \rev{rationality} sub-constraints, with the largest absolute improvements on visit duration (reduced from 33.1\% to 2.1\%) and restaurant diversity (reduced from 22.3\% to 0.9\%).

\begin{table}[!htbp]
\centering
\footnotesize
\caption{Sub-constraint failure rates (\% of 703 samples failing each constraint). Lower is better. Best results per constraint in \textbf{bold}.}
\label{tab:app_subconstraint_failures}
\begin{tabular}{l cccccc}
\toprule
Constraint & Baseline & SFT & Gemini-3.0-Pro & Score GRPO & Syn-Anchored & Anchored \\
\midrule
Within Sandbox & 4.6 & 2.1 & 8.3 & 7.8 & \textbf{1.7} & 3.4 \\
Complete Information & \textbf{0.1} & 0.6 & 1.4 & \textbf{0.1} & 0.3 & 0.9 \\
Budget Limit & 11.4 & 10.8 & 3.6 & \textbf{1.0} & 2.7 & 3.3 \\
Diverse Restaurants & 22.3 & 6.5 & 9.7 & \textbf{0.1} & 0.4 & 0.9 \\
Diverse Attractions & 8.3 & 15.5 & 1.7 & \textbf{0.1} & \textbf{0.1} & 0.6 \\
Reasonable Meal Prices & 2.1 & 0.7 & 2.1 & \textbf{0.1} & 0.4 & 0.4 \\
Visit Duration & 33.1 & 20.9 & 16.4 & \textbf{1.3} & 5.1 & 2.1 \\
\midrule
Feasibility (aggregate) & 4.6 & 2.1 & 8.3 & 7.8 & \textbf{1.7} & 3.4 \\
Rationality (aggregate) & 52.5 & 39.8 & 25.3 & \textbf{2.1} & 7.7 & 5.5 \\
\bottomrule
\end{tabular}
\end{table}

Score GRPO achieves the lowest failure rates on most individual constraints but exhibits elevated sandbox failures (7.8\%), suggesting that aggressive constraint optimization can sometimes lead to invalid entity references. Anchored GRPO achieves a better balance, with low failure rates across all constraints while maintaining higher feasibility than Score GRPO.

\subsection{Constraint success heatmap}

\begin{figure}[!ht]
\centering
\includegraphics[width=0.7\textwidth]{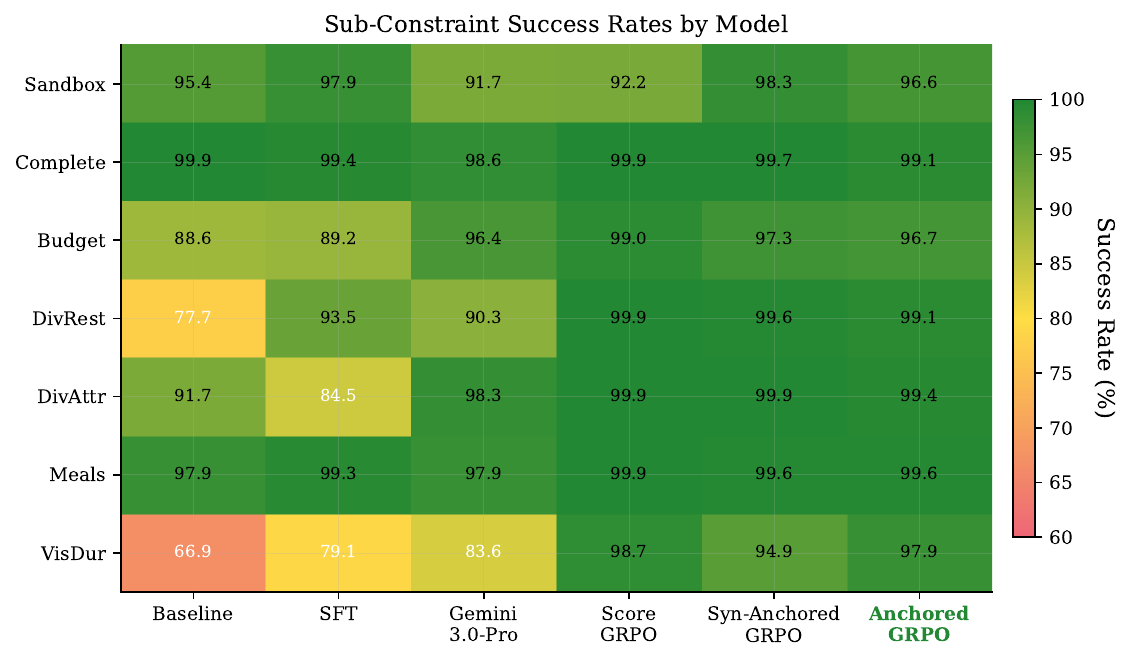}
\caption{Sub-constraint success rates by model. Darker green indicates higher success rates. The baseline struggles most with visit duration and restaurant diversity, while \rev{every GRPO variant passes each sub-constraint on at least 92\% of samples}.}
\label{fig:app_constraint_heatmap}
\end{figure}

Figure~\ref{fig:app_constraint_heatmap} visualizes sub-constraint success rates across all models as a heatmap. The baseline struggles most with visit duration (66.9\% success) and restaurant diversity (77.7\% success), while \rev{every GRPO variant passes each sub-constraint on at least 92\% of samples}. Score GRPO achieves the highest individual constraint success rates but shows slightly elevated sandbox failures, while Anchored GRPO maintains strong performance across all constraints with better balance between feasibility and rationality.

\section{Preference margin analysis}
\label{app:margins}

We analyze the margins of preference wins to assess whether improvements are decisive or concentrated at decision boundaries.

\subsection{Score margins}

\rev{Table~\ref{tab:app_llm_margins} reports} statistics on LLM and RM score margins, computed as the model's score minus the reference's score. For LLM margins, scores are on a 1 to 5 scale averaged across both judges and presentation orderings. The RM outputs unbounded logits, so absolute values are not directly interpretable, but relative comparisons are meaningful. Positive margins indicate model preference; negative margins indicate reference preference.

\begin{table}[!htbp]
\centering
\caption{Score margin statistics across all 703 samples (model minus reference). Higher mean/median indicates stronger preference for model outputs. The RM outputs unbounded logits; relative comparisons are meaningful.}
\label{tab:app_llm_margins}
\footnotesize
\setlength{\tabcolsep}{4pt}
\begin{tabular}{@{}l ccccc ccccc@{}}
\toprule
& \multicolumn{5}{c}{LLM judge margin} & \multicolumn{5}{c}{Reward model margin} \\
\cmidrule(lr){2-6} \cmidrule(l){7-11}
Model & Mean & Median & Std & Min & Max & Mean & Median & Std & Min & Max \\
\midrule
Baseline & 0.04 & 0.00 & 0.80 & $-$1.75 & 2.00 & $-$0.33 & $-$0.25 & 4.08 & $-$14.5 & 16.8 \\
Gemini-3.0-Pro & 0.24 & 0.25 & 0.65 & $-$2.25 & 2.00 & $-$0.57 & $-$0.40 & 4.01 & $-$12.2 & 12.9 \\
Score GRPO & $-$0.21 & $-$0.25 & 0.88 & $-$3.33 & 2.00 & 1.92 & 1.86 & 4.94 & $-$15.1 & 19.1 \\
Syn-Anchored GRPO & $-$0.07 & $-$0.10 & 0.89 & $-$3.20 & 2.38 & 2.00 & 1.80 & 4.56 & $-$13.6 & 16.2 \\
Anchored GRPO & \textbf{0.32} & \textbf{0.50} & 0.79 & $-$3.00 & 2.00 & \textbf{2.97} & \textbf{2.47} & 6.02 & $-$12.0 & 21.0 \\
\bottomrule
\end{tabular}
\end{table}

Anchored GRPO achieves the highest mean margin for both LLM (0.32) and RM (2.97) evaluations.

\subsection{Win rate at margin thresholds}

Table~\ref{tab:app_margin_thresholds} shows LLM win rates at increasingly strict margin thresholds. A margin greater than 0 indicates any win; greater than 0.5 indicates a moderate win (half-point advantage); greater than 1.0 indicates a decisive win (full point difference on the 1 to 5 scale).

\begin{table}[!htbp]
\centering
\caption{LLM win rates (\%) at different margin thresholds. Higher thresholds indicate more decisive wins.}
\label{tab:app_margin_thresholds}
\small
\begin{tabular}{l cccc}
\toprule
Model & $>$0 & $>$0.25 & $>$0.5 & $>$1.0 \\
\midrule
Baseline & 45.4 & 35.6 & 27.5 & 10.4 \\
Gemini-3.0-Pro & 59.6 & 46.2 & 33.3 & 8.3 \\
Score GRPO & 38.5 & 29.0 & 23.3 & 11.0 \\
Syn-Anchored GRPO & 43.2 & 35.8 & 27.0 & 14.2 \\
Anchored GRPO & \textbf{61.6} & \textbf{50.9} & \textbf{38.5} & \textbf{16.8} \\
\bottomrule
\end{tabular}
\end{table}

Anchored GRPO maintains the highest win rate at all thresholds. \rev{Its plan leads the reference by more than 0.5 points in 38.5\% of comparisons and by more than 1.0 point in 16.8\%, the highest rates among all methods.}

\FloatBarrier

\subsection{Margin distribution}

\begin{figure}[t]
\centering
\includegraphics[width=\textwidth]{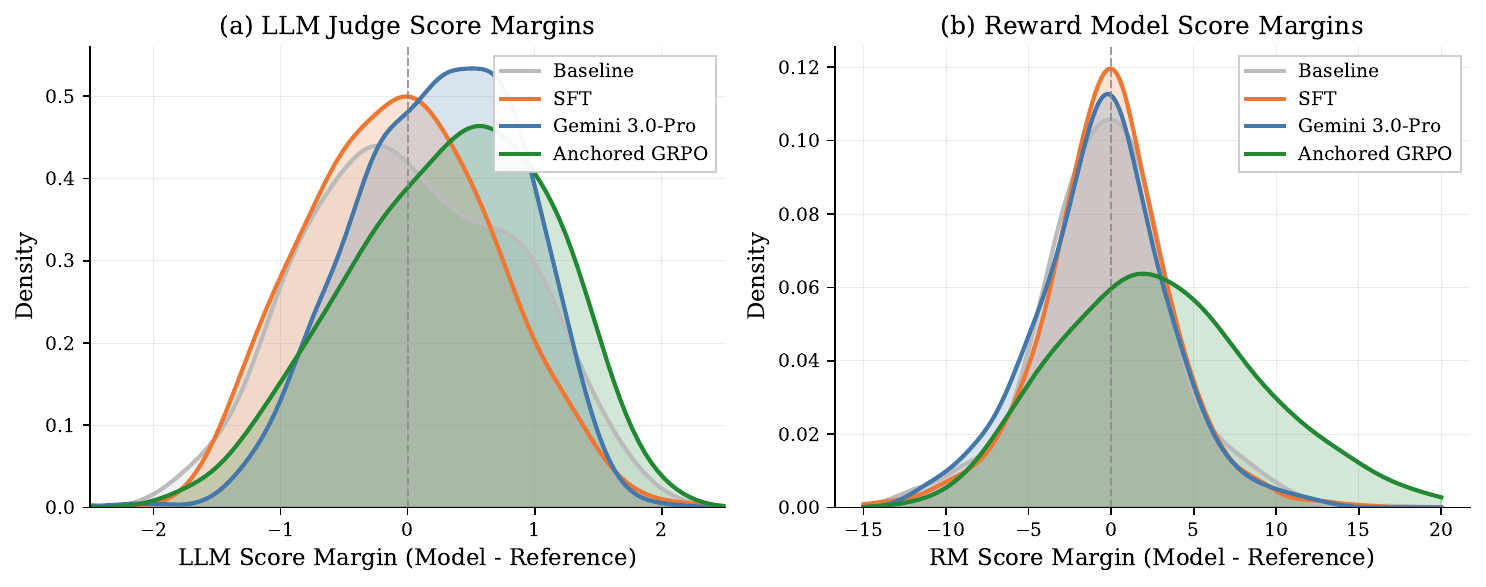}
\caption{Score margin distributions. (a) LLM judge margins: Anchored GRPO shows the most positive shift (mean $+0.32$). (b) Reward model margins: \rev{Anchored GRPO shows the largest positive shift} (mean $+2.97$). The dashed line indicates the decision boundary.}
\label{fig:app_margin_distribution}
\end{figure}

Figure~\ref{fig:app_margin_distribution} shows the distribution of score margins for the main models using kernel density estimation. Panel (a) shows LLM judge margins on the 1--5 scale: Anchored GRPO exhibits the most positive shift with mean margin $+0.32$. Panel (b) shows reward model margins: \rev{Anchored GRPO shows a clear rightward shift compared to Baseline and Gemini-3.0-Pro, with a mean margin of} $+2.97$. The vertical dashed line indicates the decision boundary where model and reference scores are equal.

\section{Additional stratification analysis}
\label{app:stratification}

We provide additional stratification analyses to complement the main paper results.

\subsection{Surpass rate among valid samples}

Table~\ref{tab:app_valid_stratification} restricts analysis to valid samples only, showing the conditional surpass rate (Final Surpass divided by Valid count) stratified by query characteristics. This isolates preference performance from constraint satisfaction.

\begin{table}[!htbp]
\centering
\small
\caption{Conditional surpass rate among valid Anchored GRPO samples. Surpass Rate = Final Surpass / Valid.}
\label{tab:app_valid_stratification}
\begin{tabular}{l ccc}
\toprule
Segment & Valid & Final Surpass & Surpass Rate \\
\midrule
\multicolumn{4}{l}{\textit{By trip length}} \\
\quad 2 days & 98 & 84 & 85.7\% \\
\quad 3 days & 219 & 196 & 89.5\% \\
\quad 4 days & 183 & 159 & 86.9\% \\
\quad 5 days & 109 & 94 & 86.2\% \\
\quad 6--7 days & 35 & 30 & 85.7\% \\
\midrule
\multicolumn{4}{l}{\textit{By budget tercile}} \\
\quad $<$\yen3,400 & 204 & 173 & 84.8\% \\
\quad \yen3,400--5,400 & 219 & 193 & 88.1\% \\
\quad $\geq$\yen5,400 & 221 & 197 & 89.1\% \\
\bottomrule
\end{tabular}
\end{table}

Conditional surpass rates among valid samples are consistent (84.8\% to 89.5\% across all segments), indicating that once plans satisfy constraints, preference performance is stable regardless of trip length or budget level.

\section{Extended held-out evaluation}
\label{app:extended_transfer}

We extend Section~\ref{subsec:transfer} to a five-method comparison on TravelPlanner and NaturalPlan, and to two additional tool-planning benchmarks beyond Table~\ref{tab:transfer}: TaskBench daily-life APIs~\citep{shen2024taskbench} and UltraTool English~\citep{huang2024planning}. All inference uses the trained checkpoints from Section~\ref{subsec:training}. Statistical significance is reported as paired-bootstrap standard error of the per-instance metric difference vs.\ Baseline ($B=10000$ resamples).

\subsection{All methods on TravelPlanner and NaturalPlan}
\label{app:tp_np_full5}

Tables~\ref{tab:app_tp_full5} and~\ref{tab:app_np_full5} extend the two held-out benchmarks of Table~\ref{tab:transfer} to all five methods. On \textsc{TravelPlanner}, Anchored GRPO retains the highest Final Pass Rate at 5.6\%; Score GRPO follows at 3.6\%, Syn-Anchored at 2.4\%, and SFT collapses to 0.0\% because it emits TripTailor entity names instead of TravelPlanner-tool-returned entities, driving sandbox-validity to zero and propagating to zero on every hard constraint. On \textsc{NaturalPlan}, the three GRPO variants stay within ${\pm}1.5$ \rev{points} of Baseline on all three tasks, while SFT regresses on Calendar Scheduling by \rev{about 6 points. Since the GRPO variants stay close to Baseline,} TripTailor training improves \emph{tool-augmented} itinerary planning specifically and does not extend to constraint reasoning over static context.

\begin{table}[!htbp]
\centering
\footnotesize
\setlength{\tabcolsep}{4pt}
\begin{minipage}[t]{0.47\textwidth}
\centering
\caption{TravelPlanner test set (\%). HC = hard constraints.}
\label{tab:app_tp_full5}
\begin{tabular}{@{}l ccc@{}}
\toprule
& \multicolumn{2}{c}{HC} & Final \\
\cmidrule(lr){2-3}
Method & Micro & Macro & Pass \\
\midrule
Baseline           & 53.6 & 3.9 & 1.1 \\
SFT (imputed)      & 0.0  & 0.0 & 0.0 \\
Score GRPO         & 51.6 & 6.1 & 3.6 \\
Syn-Anchored GRPO  & 54.2 & 6.2 & 2.4 \\
Anchored GRPO      & \textbf{62.9} & \textbf{8.3} & \textbf{5.6} \\
\bottomrule
\end{tabular}
\end{minipage}
\hfill
\begin{minipage}[t]{0.47\textwidth}
\centering
\caption{NaturalPlan exact match (\%). Trip $n=1600$; Meeting and Calendar $n=1000$.}
\label{tab:app_np_full5}
\begin{tabular}{@{}l ccc@{}}
\toprule
Method & Trip & Meeting & Calendar \\
\midrule
Baseline           & 4.9 & 16.8 & 18.6 \\
SFT (imputed)      & \rev{2.8} & 16.0 & \rev{12.3} \\
Score GRPO         & \rev{5.6} & 16.2 & \rev{18.8} \\
Syn-Anchored GRPO  & \rev{5.7} & 16.7 & \rev{19.2} \\
Anchored GRPO      & 5.1 & 16.7 & 18.7 \\
\bottomrule
\end{tabular}
\end{minipage}
\end{table}

\subsection{TaskBench daily-life APIs}
\label{app:taskbench_dailylife}

TaskBench~\citep{shen2024taskbench} evaluates LLMs on task automation through three stages: task decomposition, tool selection, and parameter prediction. We use the daily-life APIs domain (40 productivity tools spanning weather, music, calendar, shopping, and similar APIs; $n=4318$). Models receive a free-form user request and a description of the available tools, and emit a JSON dictionary containing both \texttt{task\_nodes} (which tools to invoke with which arguments) and \texttt{task\_links} (the dependency graph indicating which tool's output feeds which tool's input). Following \citet{shen2024taskbench} we report node-F1 over the predicted \rev{set} of tool names, argument-F1 over predicted (tool, argument-name, argument-value) triples, and edge-F1 over the predicted dependency edges. Edge-F1 is the metric most directly testing whether the model sequences tool calls with correct data flow. No TaskBench data was used for training.

Table~\ref{tab:app_taskbench_dailylife} reports results. Anchored GRPO is the only trained variant \rev{that improves edge-F1 over Baseline, by 1.7 points ($p<0.001$). Score GRPO and Syn-Anchored GRPO are below Baseline on the same metric, by 0.8 and 2.3 points}. SFT's argument-F1 drops from 76.55 to 2.07 while node-F1 stays at 95.89. \rev{The model selects roughly the right tools, but most of its responses write the arguments in a format that does not follow the TaskBench output schema, so the scorer cannot read them.}

\begin{table}[!h]
\centering
\caption{TaskBench daily-life APIs ($n=4318$).
$\Delta\,\text{edge-F1}$ is the paired per-instance difference vs.\
Baseline.}
\label{tab:app_taskbench_dailylife}
\small
\begin{tabular}{l cccc r}
\toprule
Method & node-F1 & arg-F1 & edge-F1 & parse-ok &
$\Delta\,\text{edge-F1}\,\pm\,\text{SE}$ \\
\midrule
Baseline           & \textbf{96.49} & \textbf{76.55} & 59.44 & 99.93 &
(reference) \\
SFT (imputed)      & 95.89 & 2.07           & 37.54 & 99.98 &
$-21.90\,{\pm}\,\rev{0.57}$ \\
Score GRPO         & 96.34 & 76.32          & 58.68 & 99.91 &
$-0.76\,{\pm}\,\rev{0.20}$ \\
Syn-Anchored GRPO  & 96.28 & 76.33          & 57.10 & 99.91 &
$-2.34\,{\pm}\,\rev{0.27}$ \\
Anchored GRPO      & 96.35 & 76.43          & \textbf{61.11} & 99.91 &
$\mathbf{+1.66\,{\pm}\,\rev{0.27}}$ \\
\bottomrule
\end{tabular}
\end{table}

\subsection{UltraTool English}
\label{app:ultratool}

UltraTool~\citep{huang2024planning} evaluates LLMs on real-world tool-utilization scenarios spanning planning, creation, and usage; we use the English split test set ($n=1000$, with 1--7 tools per instance and per-instance argument-JSON schemas). The model receives a user question and a list of tools and produces a hierarchical plan with top-level steps and sub-steps that are either \texttt{No tool required} or concrete \texttt{tool\_name(arg='value', \dots)} invocations. We report tool-set-F1 over the multiset of invoked tool names, sequence match (LCS over the predicted vs.\ gold tool-call sequence normalized by max length), and argument score (per-key normalized Levenshtein similarity averaged across argument keys, with greedy positional matching by tool name). All three metrics are deterministic and no UltraTool data is used for training.

Table~\ref{tab:app_ultratool} reports results. \rev{Anchored GRPO improves over Baseline on all three metrics, by 1.9 points on tool-set-F1, 2.6 on sequence match and 2.6 on argument score ($p<0.001$ for each). Score GRPO and Syn-Anchored GRPO stay within two standard errors of Baseline on every metric. SFT has the highest tool-set-F1 (89.33) and sequence match (83.39), so it has learned the multi-step plan format, but its argument score drops to 16.12, 33 points below Baseline. This mirrors the TaskBench argument-F1 drop on a different benchmark and tool inventory.}

\begin{table}[!h]
\centering
\caption{UltraTool English ($n=1000$). Paired
$\Delta\,{\pm}\,\text{SE}$ rows are per-instance differences vs. Baseline.}
\label{tab:app_ultratool}
\small
\begin{tabular}{l ccc}
\toprule
Method & tool-set-F1 & seq-match & arg-score \\
\midrule
Baseline           & 86.64 & 79.65 & 49.34 \\
SFT (imputed)      & \textbf{89.33} & \textbf{83.39} & 16.12 \\
Score GRPO         & 86.96 & 80.08 & 49.94 \\
Syn-Anchored GRPO  & 86.29 & 78.94 & 48.20 \\
Anchored GRPO      & 88.50 & 82.28 & \textbf{51.96} \\
\midrule
\multicolumn{4}{l}{\textit{paired}
$\Delta\,{\pm}\,\text{SE}$
\textit{vs.\ Baseline}} \\
SFT               & $+2.69\,{\pm}\,0.65$ & $+3.74\,{\pm}\,0.85$ &
$-33.22\,{\pm}\,1.38$ \\
Score GRPO        & $+0.33\,{\pm}\,0.32$ & $+0.44\,{\pm}\,0.42$ &
$+0.60\,{\pm}\,0.66$ \\
Syn-Anchored GRPO & $-0.35\,{\pm}\,0.37$ & $-0.71\,{\pm}\,0.49$ &
$-1.15\,{\pm}\,0.76$ \\
Anchored GRPO     & $\mathbf{+1.87\,{\pm}\,0.38}$ &
$\mathbf{+2.63\,{\pm}\,0.51}$ & $\mathbf{+2.61\,{\pm}\,0.73}$ \\
\bottomrule
\end{tabular}
\end{table}

\subsection{SFT on held-out tools}
\label{app:sft_collapse}
A consistent SFT failure mode appears across the extended evaluation. On TravelPlanner (Table~\ref{tab:app_tp_full5}) Final Pass is 0.0\%, with the model emitting TripTailor entity names that drive sandbox-validity to zero. On TaskBench daily-life APIs (Table~\ref{tab:app_taskbench_dailylife}) argument-F1 drops \rev{by 74 points} while node-F1 stays near baseline\rev{, because most responses do not follow the argument schema}. On UltraTool English (Table~\ref{tab:app_ultratool}) argument score drops \rev{by 33 points} while tool-set-F1 reaches the highest value among all methods. SFT retains tool-name selection across all three benchmarks but \rev{does not follow the entity and argument formats of the held-out tools}.

\section{Trajectory analysis}
\label{app:trajectory}

We analyze tool-calling behavior to understand how Anchored GRPO achieves improved constraint satisfaction.
\rev{The trajectories in this section come from a separate inference run of the Baseline and Anchored GRPO models with a different system prompt, so their validity differs slightly from Table~\ref{tab:main_results}.}

\subsection{Tool usage statistics}

Table~\ref{tab:app_tool_stats} compares tool usage between models. Anchored GRPO makes approximately 51\% more tool calls on average, with a \rev{similar spread (standard deviation 1.13 against 1.15)}.

\begin{table}[!htbp]
\centering
\small
\caption{Tool usage statistics across all 703 test samples.}
\label{tab:app_tool_stats}
\begin{tabular}{l cccccc}
\toprule
Model & N & Mean & Std & Min & Max \\
\midrule
Baseline & 703 & 5.78 & 1.15 & 0 & 10 \\
Anchored GRPO & 703 & 8.73 & 1.13 & 0 & 12 \\
\bottomrule
\end{tabular}
\end{table}

\begin{revenv}
Table~\ref{tab:app_token_cost} gives the token counts per plan, measured with the Qwen3 tokenizer. Generated tokens include the tool-call blocks, and the final context is the full conversation at the end of the trajectory without the tool schemas.

\begin{table}[!htbp]
\centering
\revcolor
\small
\caption{\revcolor{}Tokens per plan, averaged over 703 test samples.}
\label{tab:app_token_cost}
\begin{tabular}{l ccc}
\toprule
 & Baseline & Anchored GRPO & Ratio \\
\midrule
Tool calls & 5.78 & 8.73 & 1.51 \\
Generated tokens & 1,015 & 1,185 & 1.17 \\
Final context & 2,357 & 2,917 & 1.24 \\
\bottomrule
\end{tabular}
\end{table}
\end{revenv}

\subsection{Tool frequency by type}

Table~\ref{tab:app_tool_frequency} shows the total number of calls to each tool type across all test samples. Anchored GRPO substantially increases usage of search\_trains (+186\%), search\_attractions (+74\%), and search\_restaurants (+67\%), \rev{which reflects more exploration of the options}.

\begin{table}[!htbp]
\centering
\small
\caption{Total tool calls by type across 703 test samples. A. GRPO = Anchored GRPO.}
\label{tab:app_tool_frequency}
\begin{tabular}{l ccc}
\toprule
Tool & Baseline & A. GRPO & Change \\
\midrule
search\_flights & 1342 & 1278 & $-$5\% \\
search\_trains & 488 & 1397 & +186\% \\
search\_accommodations & 706 & 855 & +21\% \\
search\_attractions & 817 & 1422 & +74\% \\
search\_restaurants & 713 & 1188 & +67\% \\
\midrule
Total & 4066 & 6140 & +51\% \\
\bottomrule
\end{tabular}
\end{table}

\subsection{Validity rate by tool call count}

Table~\ref{tab:app_validity_by_calls} shows validity rates stratified by the number of tool calls in each trajectory. \rev{Most baseline trajectories use 5 to 8 calls, and their validity stays near 50\% in both ranges (51.5\% and 46.6\%). Almost all Anchored GRPO trajectories use 7 or more calls, with 89.9\% validity at 7 to 8 calls and 93.5\% at 9 or more. Anchored GRPO learned to use the additional calls, while more calls alone do not help the baseline.}

\begin{table}[!htbp]
\centering
\caption{Validity rate by tool call count.}
\label{tab:app_validity_by_calls}
\begin{tabular}{l cccc}
\toprule
& \multicolumn{2}{c}{Baseline} & \multicolumn{2}{c}{Anchored GRPO} \\
\cmidrule(lr){2-3} \cmidrule(lr){4-5}
Tool Calls & Count & Valid \% & Count & Valid \% \\
\midrule
$\leq$4 & 3 & 0.0 & 2 & 0.0 \\
5--6 & 472 & 51.5 & 5 & 100.0 \\
7--8 & 223 & 46.6 & 298 & 89.9 \\
$\geq$9 & 5 & 60.0 & 398 & 93.5 \\
\bottomrule
\end{tabular}
\end{table}

\subsection{Turn distribution}

Anchored GRPO converges to a consistent 4-turn interaction pattern (97.0\% of samples), while the baseline shows more variance, with the majority at 2 or 3 turns. This suggests that Anchored GRPO learned a systematic planning approach: initial search, refinement via additional tool calls, and finalization.

\begin{table}[!htbp]
\centering
\caption{Distribution of conversation turns (assistant responses) per trajectory.}
\label{tab:app_turn_distribution}
\begin{tabular}{l cc}
\toprule
Turns & Baseline & Anchored GRPO \\
\midrule
1 & 2 (0.3\%) & 2 (0.3\%) \\
2 & 394 (56.0\%) & 0 (0.0\%) \\
3 & 228 (32.4\%) & 17 (2.4\%) \\
4 & 79 (11.2\%) & 682 (97.0\%) \\
5 & 0 (0.0\%) & 2 (0.3\%) \\
\bottomrule
\end{tabular}
\end{table}

\section{Evaluation rubrics}
\label{app:rubrics}

We provide the complete prompts for all evaluation rubrics used in our experiments. All rubrics use a 1 to 5 scoring scale. Plans are rendered via a deterministic JSON-to-narrative template before presentation, so formatting is identical across comparisons.

\subsection{TripTailor training rubric}

This is the rubric from \citet{wang2025triptailor}, used during GRPO training with \rev{Gemini-2.5-Flash-Lite} as the judge.

\begin{tcolorbox}[breakable, colback=gray!5,colframe=gray!50,title=TripTailor Personalization Rubric,fonttitle=\small\bfseries]
\footnotesize
\textbf{Evaluation Criteria and Key Factors:}

\textbf{Experiences}: Consider both variety and depth. While a diverse range of activities is beneficial, immersive and well-planned experiences that align closely with traveler interests should also be recognized.

\textbf{Itinerary Intensity}: Evaluate how well the plan matches the traveler's desired itinerary intensity (e.g., relaxed, moderate, packed). Consider the balance between activities and free time, as well as the pacing of the trip.

\textbf{Cuisine}: Assess the suitability of dining choices to the traveler's stated preferences, including cuisine category and alignment with budget and meal price range.

\textbf{Accommodations}: Evaluate the quality, comfort, and overall fit with the traveler's stated preferences, including accommodation category and budget range.

\textbf{Transportation}: Assess the practicality of transportation options with a focus on departure and return times, convenience, cost, and suitability for the traveler's preferences.

\textbf{Total Budget Consideration}: Staying within the budget is essential, but an itinerary that justifies slightly higher costs through premium experiences is viewed positively, whereas strict cost-cutting at the expense of premium experiences is seen as unfavorable.

\textbf{Scoring}: 5 = exceeds expectations, perfectly aligned; 4 = largely meets needs, minor gaps; 3 = partially satisfies, lacks depth; 2 = barely meets expectations, significant gaps; 1 = fails to address query entirely.
\end{tcolorbox}

\subsection{Paraphrased rubric}

This rubric assesses the same underlying dimensions as the TripTailor training rubric but uses user-centric framing \rev{and no} technical constraint language.

\begin{tcolorbox}[breakable,colback=gray!5,colframe=gray!50,title=Paraphrased Rubric,fonttitle=\small\bfseries]
\footnotesize
You are comparing two travel itineraries for the same trip request. Evaluate which plan better meets the traveler's needs.

\textbf{Preference Alignment}: Do the selected attractions, dining venues, and activities match what the traveler specifically asked for? Consider stated interests, cuisine preferences, and activity types.

\textbf{Practical Fit}: Are the hotel category and price appropriate? Are transportation choices sensible for the route and budget? Is the overall cost reasonable given the stated budget?

\textbf{Schedule Quality}: Does the daily pacing match the traveler's stated intensity preference (relaxed/moderate/packed)? Are time allocations realistic for each activity?

\textbf{Overall Value}: Considering the budget, does the plan deliver good value? Does it make smart tradeoffs, or does it waste money on some things while skimping on others?

\textbf{Scoring}: 5 = excellent, thoughtfully addresses all preferences; 4 = good, meets most needs well; 3 = adequate, covers basics; 2 = weak, misses important preferences; 1 = poor, fails to address needs.
\end{tcolorbox}

\subsection{Balanced rubric}

This rubric takes a deliberately orthogonal approach\rev{. It replaces the domain-specific criteria (cuisine, accommodations, transportation) with} general plan quality dimensions.

\begin{tcolorbox}[breakable,colback=gray!5,colframe=gray!50,title=Balanced Rubric,fonttitle=\small\bfseries]
\footnotesize
Compare two travel itineraries for the same trip request. Determine which plan would result in a better travel experience.

\textbf{Preference Alignment}: Does the plan address what the traveler specifically asked for? Consider their stated interests, budget tier, dining preferences, and activity types.

\textbf{Logical Flow}: Do activities connect sensibly? Consider geographic proximity, time-of-day appropriateness, and natural progression through the trip.

\textbf{Completeness}: Does the plan feel finished and ready to execute? Are there clear details for accommodation, transportation, and activities? No unexplained gaps?

\textbf{Overall Quality}: Stepping back, which plan would you recommend to a friend? Which delivers a more satisfying trip experience?

\textbf{Scoring}: 5 = excellent, would enthusiastically recommend; 4 = good, solid plan; 3 = adequate, acceptable; 2 = weak, notable problems; 1 = poor, would not recommend.
\end{tcolorbox}

\begin{revenv}
\section{Human evaluation}
\label{app:human_eval}

We ran a human evaluation of three systems on the full TripTailor test set: the baseline, Gemini-3.0-Pro and Anchored GRPO. This gives 2,109 comparisons. Seven professional annotators, contracted through a commercial annotation vendor, rated them on an annotation platform. The study was approved through an internal review at Booking.com. Each comparison showed a model plan and the human reference plan for the same request. Both plans were unlabeled, appeared in random order and were rendered from their JSON by the same template. Raters scored each plan from 1 to 5 using the six criteria and the scale of the TripTailor rubric (Appendix~\ref{app:rubrics}). As for \rev{the LLM judges}, a model plan wins only if its rating is strictly higher than the reference's, and Final Surpass (human) is Valid $\wedge$ human win.

The Anchored GRPO plans for this study come from an inference run made during development, with one additional sentence in the system prompt. They are valid on 79.9\% of requests, against 91.6\% for the plans in Table~\ref{tab:main_results}. Validity in Table~\ref{tab:app_human_eval} is computed on the plans shown to raters\rev{, so it differs slightly from Table~\ref{tab:main_results} for all three systems}.

\begin{table}[h]
\centering
\revcolor
\small
\caption{\revcolor{}Human evaluation on the TripTailor test set (703 requests per system).}
\label{tab:app_human_eval}
\begin{tabular}{l ccc}
\toprule
System & Valid & Human win & Final Surpass (human) \\
\midrule
Baseline (Qwen3-4B) & 46.5 & 18.2 & 7.8 \\
Gemini-3.0-Pro & 73.1 & 23.9 & 16.1 \\
Anchored GRPO & 79.9 & 21.6 & 16.9 \\
\bottomrule
\end{tabular}
\end{table}

Under Final Surpass (human), Anchored GRPO more than doubles the baseline ($p<0.001$, paired bootstrap), and the difference from Gemini-3.0-Pro is not significant ($p=0.68$). As in Section~\ref{subsec:analysis}, most of the gain over the baseline comes from validity. The comparison with Gemini-3.0-Pro is indirect, since both systems were rated against the same references and not against each other.

Human raters gave the model plan and the reference the same rating in 56\% of the comparisons, and a tie does not count as a win, which lowers human win rates for every system. Each comparison was rated by one annotator, so we cannot report agreement between raters. Raters gave slightly higher ratings to the plan shown first. The model plan was shown first in 369 of the 703 requests, with the same order for all three systems, so this changes the reported win rates by less than half a point.

\section{Additional baselines}
\label{app:extra_baselines}

\textbf{Final-plan-only SFT} fine-tunes the base model to write the reference plan directly from the request, without tool calls. \textbf{Best-of-$N$ with a constraint filter} draws $N$ trajectories from the base model and keeps one that passes all constraints, if there is one. \textbf{LLM reranking} scores the same candidates with an LLM judge and keeps the one with the highest score. \textbf{Anchored DPO} samples candidate trajectories from the base model through the same tool harness, scores them with the training reward and builds preference pairs \rev{between their final plans}. \textbf{Constraint-only GRPO} trains like Anchored GRPO, with the same gate and rule-based terms and without the preference term.

For Anchored DPO we evaluated nine configurations that vary $\beta$, the learning rate, the number of epochs and the data size. Table~\ref{tab:extra_baselines} reports the configuration with the highest validity, retrained on 1,800 pairs. The other configurations, and three rounds of an iterated on-policy variant, reach between 47.8\% and 57.9\% validity. With the constraint filter, best-of-$N$ reaches 55.2\%, 60.3\% and 64.6\% validity at $N=2$, 4 and 8. This is the share of requests where at least one of the $N$ candidates is valid, so no selection rule over these candidates can reach a higher validity.

These runs were judged with a single call to the training judge, so we do not compare their LLM win rates with Table~\ref{tab:main_results}. Table~\ref{tab:app_extra_baselines_full} gives the constraint metrics, which use the checker of Table~\ref{tab:main_results}. Constraint-only GRPO, the closest baseline, is significantly below Anchored GRPO on all three measures of Table~\ref{tab:extra_baselines} ($p \le 0.02$, paired bootstrap).

\begin{table}[h]
\centering
\revcolor
\small
\caption{\revcolor{}Full metrics for the additional baselines (703 requests).}
\label{tab:app_extra_baselines_full}
\begin{tabular}{l cc cc ccc}
\toprule
& \multicolumn{2}{c}{Feasibility} & \multicolumn{2}{c}{Rationality} & & & \\
\cmidrule(lr){2-3} \cmidrule(lr){4-5}
Method & Micro & Macro & Micro & Macro & Valid & RM win & Valid$\wedge$RM \\
\midrule
Final-plan-only SFT & 47.7 & 0.0 & 38.0 & 0.0 & 0.0 & 19.1 & 0.0 \\
Best-of-8, constraint filter & 97.1 & 94.6 & 90.8 & 66.3 & 64.6 & 62.3 & 42.8 \\
LLM reranking, $N=2$ & 96.1 & 92.3 & 86.7 & 49.9 & 48.2 & 52.5 & 28.2 \\
LLM reranking, $N=4$ & 96.2 & 92.7 & 86.1 & 48.9 & 47.5 & 53.1 & 28.6 \\
LLM reranking, $N=8$ & 96.6 & 93.2 & 86.0 & 47.9 & 46.1 & 53.9 & 28.7 \\
Anchored DPO & 96.0 & 92.2 & 92.9 & 68.7 & 64.2 & 57.5 & 39.3 \\
Constraint-only GRPO & 95.7 & 92.7 & 98.5 & 94.6 & 88.6 & 61.6 & 54.5 \\
\midrule
Anchored GRPO & 97.9 & 96.6 & 98.5 & 94.5 & 91.6 & 67.7 & 62.0 \\
\bottomrule
\end{tabular}
\end{table}

\section{Other base models}
\label{app:backbones}

We train Qwen3-8B and Gemma-4-E4B-it with the same recipe as the main model, on 4 H100 GPUs. Table~\ref{tab:app_backbones} gives the results. Gemma-4-E4B-it starts with the same validity as Qwen3-4B-Instruct-2507 and a higher reward-model win rate, and training raises both. Qwen3-8B predates the 2507 release of Qwen3-4B and starts lower on validity. Training raises its validity by 21.5 points, and its reward-model win rate stays close to that of the untrained model. As for the baselines of Appendix~\ref{app:extra_baselines}, these runs were judged by the training judge only, so we do not report LLM win rates.

\begin{table}[h]
\centering
\revcolor
\small
\caption{\revcolor{}Anchored GRPO on other base models (703 requests).}
\label{tab:app_backbones}
\setlength{\tabcolsep}{4pt}
\begin{tabular}{@{}ll ccccc@{}}
\toprule
Base model & & Feas.\ Macro & Rat.\ Macro & Valid & RM win & Valid$\wedge$RM \\
\midrule
\multirow{2}{*}{Qwen3-4B-Instruct-2507} & Untrained & 95.4 & 47.5 & 46.7 & 46.5 & 24.5 \\
 & Anchored GRPO & 96.6 & 94.5 & 91.6 & 67.7 & 62.0 \\
\midrule
\multirow{2}{*}{Gemma-4-E4B-it} & Untrained & 78.5 & 53.1 & 46.7 & 60.9 & 34.0 \\
 & Anchored GRPO & 94.0 & 88.6 & 84.6 & 81.2 & 68.3 \\
\midrule
\multirow{2}{*}{Qwen3-8B} & Untrained & 46.5 & 57.9 & 35.4 & 45.0 & 15.9 \\
 & Anchored GRPO & 68.3 & 76.5 & 56.9 & 43.4 & 26.3 \\
\bottomrule
\end{tabular}
\end{table}

\section{Open-weights judges}
\label{app:open_judges}

We re-score the plans of Table~\ref{tab:main_results} with Llama-3.3-70B and Mistral-Small-3.2, accessed through OpenRouter at temperature 0, with the TripTailor rubric and both presentation orders. As in Table~\ref{tab:main_results}, a sample counts as a win if the model's average score strictly exceeds the reference's. We leave out the few requests where one ordering could not be scored (at most five per system). Table~\ref{tab:app_open_judges} in Section~\ref{subsec:evaluator_robustness} gives the win rates. Both open judges are stricter than GPT-4o and Claude-4.5-Haiku for every system, and both rank Anchored GRPO first and Gemini-3.0-Pro second.

\section{Limitations}
\label{app:limitations}

We train on one domain, travel planning on TripTailor, with base models of 4B to 8B parameters. The method needs reference outcomes and programmatic constraint checks, and it calls an LLM judge during training. Plan quality is mostly measured with LLM judges and a learned reward model. We check the ranking with two open-weights judges (Appendix~\ref{app:open_judges}) and with a human evaluation (Appendix~\ref{app:human_eval}). Data conversion, the synthetic anchors and the training judge use closed models. On held-out benchmarks such as TravelPlanner, absolute success rates remain low for all systems we tested.
\end{revenv}

\end{document}